%% file: main.tex
\pdfoutput=1
\documentclass[10pt,twocolumn,letterpaper]{article}
\usepackage[T1]{fontenc}
\usepackage{newtxtext}
\usepackage[margin=0.75in,columnsep=0.25in]{geometry}
\usepackage[numbers,sort&compress]{natbib}
\usepackage{hyperref}
\hypersetup{colorlinks=true,linkcolor=black,citecolor=black,urlcolor=black}
\usepackage{titlesec}

\input{html2tex_compat.tex}
\usepackage{newtxmath}

\titleformat{\section}{\normalfont\large\bfseries}{\thesection}{0.6em}{}
\titleformat{\subsection}{\normalfont\normalsize\bfseries}{\thesubsection}{0.5em}{}
\titlespacing*{\section}{0pt}{12pt plus 4pt minus 4pt}{6pt plus 2pt minus 2pt}
\titlespacing*{\subsection}{0pt}{8pt plus 4pt minus 4pt}{2pt plus 2pt minus 1pt}

\title{\Large\bfseries Train or Select? How to Spend a Few Anomaly Labels}
\author{Alexander Apartsin$^{1}$\quad Yehudit Aperstein$^{2}$\\[3pt]{\normalsize $^{1}$School of Computer Science, Faculty of Sciences, Holon Institute of Technology (HIT), Holon, Israel}\\{\normalsize $^{2}$Intelligent Systems, Afeka Academic College of Engineering, Tel-Aviv, Israel}}
\date{}

\hypersetup{pdftitle={Train or Select? How to Spend a Few Anomaly Labels}, pdfauthor={Alexander Apartsin, Yehudit Aperstein}}
\begin{document}
% Full-width title, author block and abstract above the two columns. \@maketitle
% (not \maketitle, which itself calls \twocolumn) inside the optional argument.
\makeatletter
\twocolumn[{%
\vspace*{-1.5\baselineskip}
\@maketitle
\vspace{-1.2\baselineskip}
\noindent\begin{minipage}{\textwidth}
\small\noindent\textbf{Abstract.} Banks look for fraud and factories for faulty parts, with few confirmed cases. What is the best way to spend these labels? We compare three options. The first is model selection: many unsupervised detectors learn from normal records only, and the labels pick the best one. The second is semi-supervised detection: a detector learns from the normal records, guided by the labeled anomalies. The third is supervised classification: a classifier learns to separate the labeled anomalies from the normal records. Model selection can be no better than the best detector available; the other two can go beyond it, but learn from very few examples. We first clean the benchmark data, removing repeated and contradictory records, anomalies that a simple threshold finds, and datasets that remain trivial. We then give each option the same five labels on 294 tabular tasks, most derived from classification data. TabPFN, pretrained on synthetic tables, matches or beats model selection on 98\% of the tasks, even with 84 detectors to choose from. On average it also exceeds a hypothetical upper limit: a perfect choice of detector, made with the test answers known. The labels may show only one type of anomaly, while a new type appears later. On the new type, pretrained models do about as well as a standard detector that uses no labels; all other trained methods do worse. When both types appear together, pretrained classifiers are clearly best. For such tables, a few labels are best spent on training a pretrained classifier.

\end{minipage}
\vspace{1.2\baselineskip}
}]
\makeatother
\thispagestyle{plain}

\section{Introduction}\label{1-introduction}

A bank confirms five fraudulent transactions; a factory confirms five faulty parts. Each has plenty of normal records and several ways to look for anomalies. What is the best way to spend the five confirmed cases? This paper compares three options (Figure 1).

\begin{itemize}
\tightlist
\item
  \textbf{Model selection.} Many unsupervised detectors, with different algorithms and settings, are trained on the normal records only, and the labels are used to pick the best one. No detector is best on every dataset \cite{ref1, ref2}, so the choice matters, and five labels only have to settle that one choice. The price is a limit: the result can be no better than the best detector available, and five labels may even point to the wrong one.
\item
  \textbf{Semi-supervised detection.} A detector learns from the normal records, and the labels guide its training \cite{ref9, ref10, ref11, ref12, ref13, ref15}. It can do better than every unsupervised detector, and it is often expected to find new types of anomalies too \cite{ref20}.
\item
  \textbf{Supervised classification.} An ordinary classifier learns to separate the labeled anomalies from the normal records. It can also do better than every detector. The risk is that five examples are very few to learn from, and if they cover only one type of anomaly, the classifier may miss the others. Classifiers pretrained on many synthetic tables, such as TabPFN \cite{ref18} and TabICL \cite{ref78}, are applied to a new table without further training of the model, which may let them cope with very few labels.
\end{itemize}

\begin{figure*}[t]
\centering
\includegraphics[width=\textwidth]{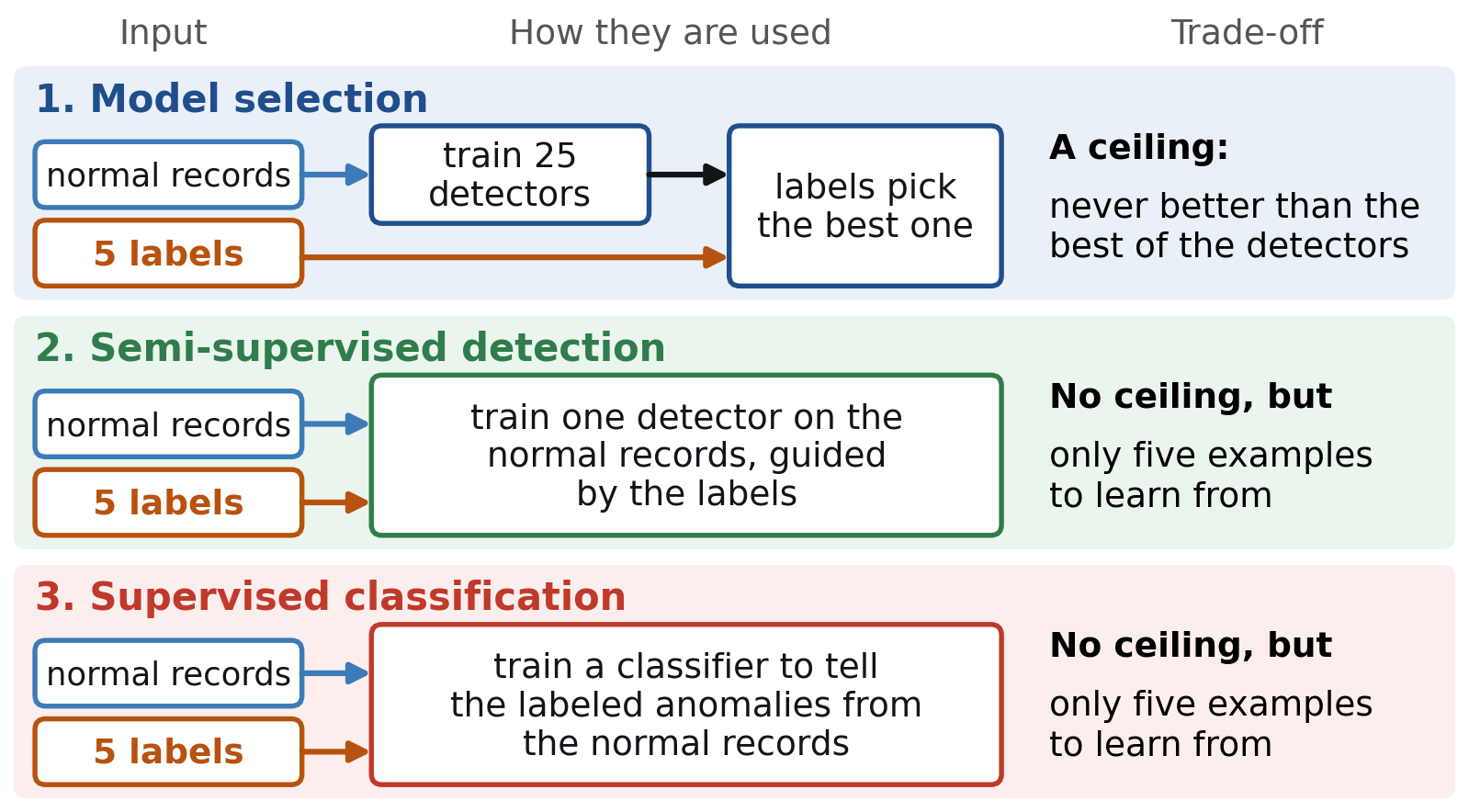}
\Description{Diagram with three rows, each with the inputs normal records and 5 labels. Model selection: train 25 detectors on the normal records, the labels pick the best one; a ceiling, never better than the best of the detectors. Semi-supervised detection: train one detector on the normal records, guided by the labels; no ceiling, but only five examples to learn from. Supervised classification: train a classifier to tell the labeled anomalies from the normal records; no ceiling, but only five examples to learn from.}
\caption{\textbf{Figure 1.} Three ways to spend the same five labels. Selection asks little of the labels but is limited by its detectors; training has no such limit but must learn from five examples.}
\end{figure*}

Which option wins depends on how low the limit of selection is and how much can be learned from five examples. We measure both on 294 tasks at a 2\% anomaly rate, and again on 58 separate datasets with genuine anomalies. A further 59 tasks separate known from new types of anomalies. Three findings stand out.

\begin{enumerate}
\tightlist
\item
  \textbf{Choosing a detector has a low ceiling.} On a scale where a random ranking scores about zero and a perfect one scores one, five labels used to choose among 25 detectors reach 0.068. A perfect choice, made by someone who already knows the test answers, would reach only 0.105. We call this limit the \emph{ceiling}. With a larger pool of up to 85 detectors it rises to 0.155.
\item
  \textbf{On average, pretrained classifiers go far beyond the ceiling.} With the same five labels, TabPFN reaches 0.225. Even one label used to train it gives more on average (0.137) than all available labels, 56 to 600 per task, used to choose among the 25 detectors (0.081). Without pretraining, the best of six semi-supervised detectors (0.130) and the best classifier (0.145) pass it by much less. The lead is largest on tables whose anomalies are easy to learn when many labels are available.
\item
  \textbf{On new types of anomalies, no option is shown to beat detectors that use no labels.} When the labels show one type and another type appears, every method trained on the labels without pretraining falls below a standard detector. The pretrained models stay level with it on average; for TabPFN and TabICL an average loss of more than 0.02 is ruled out. When both types appear together, the pretrained models score highest.
\end{enumerate}

\textbf{In practice:} on tables like these, with normal records and a few confirmed anomalies, train a pretrained classifier. With no confirmed cases yet, start with one standard detector and review its alerts.

Earlier benchmarks compare algorithms that are trained on a few labels \cite{ref1, ref3}. They leave open whether the labels are better spent on choosing a detector, and how far the best possible choice could go. This paper adds:

\begin{itemize}
\tightlist
\item
  \textbf{an exchange rate between the two uses of labels}: how many labels for choosing a detector one label for training is worth (Table 2);
\item
  \textbf{an account of what selection misses}: how much of the lead of training more labels could recover, how much only hindsight could, and how much lies beyond any choice, for 25 detectors and for a larger pool;
\item
  \textbf{two tests of how far the advice holds}: one with a known and a new anomaly type, and one on 58 datasets with genuine anomalies, for which the main rules were set before any method was scored.
\end{itemize}

Two conditions set the scope. The tasks are tabular, and most are derived from classification data (Section 3.1). Every method has a sample of normal data.

\section{Related work}\label{2-related-work}

\textbf{Learning from a few labeled anomalies.} Surveys cover the semi- and weakly supervised settings \cite{ref7, ref8}. ADBench \cite{ref1} reports that with 1\% labeled anomalies most semi-supervised methods outperform the best unsupervised one. WSADBench \cite{ref3} is the closest benchmark. It asks which of 36 algorithms detects best when labels are few, coarse or wrong, and it finds the pretrained tabular models LimiX and TabPFN \cite{ref18} in the first two places with three to ten labels, which agrees with our ranking. In a further table it places TabICL above TabPFN with five labels, while TabPFN is slightly ahead here. It does not use the labels to choose a detector and does not measure the ceiling of selection, the two points this paper adds (Table C2). FlexTab \cite{ref91}, a pretrained model with its own decoder for anomalies, leads TabICL and TabPFN in its authors' tests when 1\% of the anomalies are labeled and falls behind them when all are; we include it in our comparison. USE-AD \cite{ref94} adds a small trained part to a pretrained tabular model and learns from eight labeled anomalies and many unlabeled records. In a simulation with two or ten features and no pretrained model, KNN and LOF did best when fewer than about 20 anomalies were labeled \cite{ref96}.

\textbf{New anomaly types.} Görnitz et al. \cite{ref20} argued that semi-supervised detectors generalize to new anomaly types better than supervised classifiers. Open-set supervised anomaly detection trains on a few known anomalies and is scored on new ones, so far mainly on images \cite{ref87, ref88}. For deep detectors, labeled anomalies can help on similar unseen types and harm on different ones \cite{ref92}. Our two-type test asks this question for tables, with two references: a detector that uses no labels, and the ceiling of selection. WSADBench \cite{ref3} raises the share of new types among the test anomalies and reports that tabular foundation models and CatBoost lose least and stay competitive even when new types dominate. Our test starts from five labels and scores the new type on its own, against a fixed detector and the ceiling, with intervals. When the labels show a single type, no method trained on them clearly beats the label-free detector there.

\textbf{Choosing a detector.} Without labels, no internal strategy reliably beats a naive baseline \cite{ref29}. With labels, earlier work tunes detectors on small validation sets \cite{ref4} or weights them \cite{ref5}. Another study combines configurations without labels \cite{ref6}. All three report the best detector in hindsight, and so does a study that selects detectors for time series from the features of the series \cite{ref97}. In language modeling, two studies compare similar uses of a few labels. Choosing prompts with a few examples is only slightly better than choosing at random \cite{ref98}. Clean examples kept for validation are used better when a model is trained on them \cite{ref99}. We ask the question for anomaly detection, where choosing a detector has a ceiling that can be measured. Appendix C covers this work and further related studies (Table C1).

\section{Data, methods and protocol}\label{3-data-methods-and-protocol}

\subsection{Tasks, cleaning and metric}\label{31-tasks-cleaning-and-metric}

\textbf{Tasks.} The tasks come from two collections of MacrOData \cite{ref51}. OvrBench turns classification tables into anomaly-detection tasks: the largest class is the normal data, and records of all other classes are the anomalies. The anomalies of one task can thus belong to several classes; the published files do not record the classes. OddBench holds tables in which one value of the label is taken as the anomaly, such as a failed campaign. No main task shares a source with the data used during development: tables from ADBench \cite{ref1}, the collection of Campos et al. \cite{ref2} and other datasets of MacrOData. The collections keep only tables on which a random forest trained with all labels separates the anomalies to some degree (for OddBench, a ROC-AUC of at least 60\%). The results therefore describe anomalies that can be learned, and Section 4.3 shows how much depends on this. Both this filter and the removal of easy anomalies described next favor trained methods.

\textbf{Cleaning.} Public tables repeat records, label the same record both normal and anomalous, and often contain anomalies that one threshold finds. Such data make every method look good or reward methods that find only the easy anomalies. We clean every table with the open-source tool adnorm 0.2.0 before any method sees it. The tool removes repeated and contradictory records. It then removes the \emph{easy} anomalies, which a threshold on one column, or on one axis after a PCA rotation, already finds, and it drops tasks that are then trivial or too small. No step looks at the score of a detector. This leaves \textbf{294 tasks} (284 from OvrBench, 10 from OddBench) from 277 source families; a family is the repository or table library of a dataset. Appendix A gives the rules and counts.

\textbf{Metric.} Every method is scored by base-rate-normalized average precision, \(\mathrm{ap\_norm} = (\mathrm{AP} - r)/(1 - r)\) with \(r\) the anomaly rate. Average precision itself depends on that rate \cite{ref61}; our metric rescales it linearly, and precision-recall gain \cite{ref63} does so on a harmonic scale. The score is close to zero for a random ranking and one for a perfect one.

\subsection{The three options and the ceiling}\label{32-the-three-options-and-the-ceiling}

\textbf{Model selection.} The candidates are 25 classical detectors from PyOD \cite{ref49}: Isolation Forest \cite{ref64}, LOF \cite{ref65}, KNN \cite{ref66}, ECOD \cite{ref67}, COPOD \cite{ref68}, HBOS \cite{ref69}, PCA \cite{ref70}, CBLOF \cite{ref71} and LODA \cite{ref72}, several of them with different settings. They are trained on the normal records only. Selection scores each detector by the average share of validation normals that rank below a labeled anomaly, and picks the detector with the highest share. The \textbf{default detector} uses no labels: it is LOF with 10 neighbors, which had the best average on the development data.

\textbf{Semi-supervised detection.} DevNet, PReNet, Deep SAD, FEAWAD and RoSAS \cite{ref9, ref10, ref11, ref12, ref13} are deep detectors that learn from the training normals and the labeled anomalies. XGBOD \cite{ref15} trains boosted trees on the features plus the scores of the 25 detectors. These six are trained from scratch on each task. FlexTab \cite{ref91} is a pretrained alternative: its anomaly model was pretrained on about 300,000 real tables and is applied to a new table without further training.

\textbf{Supervised classification.} Each classifier sees up to 2,000 training normals as one class and the labeled anomalies as the other. Without pretraining we use logistic regression, random forest \cite{ref74}, XGBoost \cite{ref75} and CatBoost \cite{ref89}. With pretraining we use TabPFN 3.5 \cite{ref18, ref76}, which its developers state was pretrained on synthetic tables only \cite{ref93}, and TabICL 2 \cite{ref78}. Two further pretrained classifiers, LimiX 2 \cite{ref90} and the classifier of FlexTab \cite{ref91}, are run on the same tasks; the tables state where they have five repetitions. Every method runs at fixed settings, and none is tuned per task (Appendix B.1). We call the semi-supervised detectors and the classifiers together \emph{learners}.

\textbf{A pretrained detector without labels.} ZEN \cite{ref95} scores a record by its distances to the training normals inside a frozen TabPFN. We run it on the same weights as our TabPFN classifier, so that it shows what the pretrained model gives before any label is used.

\textbf{The ceiling} is the best of the 25 detectors, chosen in hindsight on each evaluation set (\(O_S\) in the tables). It is generous to selection, because it also rewards luck on a small evaluation set. We also give selection a \textbf{larger pool}, which adds ten deep detectors, a wider grid of settings, and detectors that are pretrained and need no training on the task (up to 85 candidates, a median of 84 on the main tasks; Appendix B.2). Its limit is always called the \emph{ceiling of the larger pool}; \emph{the ceiling} alone refers to the 25 detectors.

\subsection{Protocol}\label{33-protocol}

The normal records of each task are split 60/20/20 into training, validation and test normals. In each repetition the anomalies and the test normals are split in half: one half can be labeled, the other is used for evaluation. Five labels are drawn at random; this budget counts confirmed anomalies, not the records reviewed to find them (Section 4.6 covers labels from alerts). Every method gets the same labels and is scored on the same evaluation sets at a 2\% anomaly rate. Such a set holds a median of 12 anomalies, so each score averages ten draws of the anomalies in each of ten repetitions. Differences are paired within a task, and their 95\% intervals come from 10,000 bootstrap resamples of the source families.

Three words have a fixed meaning. Two methods are \emph{level} when the 95\% interval of their average difference includes zero, so no difference was detected. On a single task, TabPFN \emph{matches} a method when it scores at most 0.02 lower. An analysis or a margin is \emph{exploratory} when it was chosen after the results were known, as the margin of 0.02 was.

The success criteria were set in advance. For the main tasks this was done with the scores before cleaning known, and the cleaning left 139 of the 294 tasks unchanged. For the 58 separate datasets, the four criteria of Section 4.5 were written before any method was scored. Of the 49 criteria, twelve are not fully met; they concern new anomaly types, the combination of TabPFN with detectors, whether FlexTab scores higher than TabPFN, and one label for training against all labels for choosing in the larger pool. Appendix B.7 lists all of them and seven further ones on secondary questions, of which five are not met.

\section{Results}\label{4-results}

\subsection{Which option wins}\label{41-which-option-wins}

Pretrained classifiers win by a wide margin (Figure 2a, Table 1). Five labels raise the mean score only slightly when they choose a detector, more when they guide the best semi-supervised detector trained from scratch, and most when they train a pretrained classifier: TabPFN leads selection by 0.157 and XGBOD by 0.096. TabICL is close behind TabPFN. LimiX, run with five repetitions, scores highest: it leads TabPFN by 0.020 {[}+0.015, +0.026{]} (exploratory). The FlexTab classifier is close behind TabPFN.

\textbf{Only the pretrained models show the large gain.} Without pretraining, and with one fixed setting per method, the two ways of training are close: random forest is level with XGBOD (\ensuremath{-}0.004 {[}\ensuremath{-}0.010, +0.003{]}), and CatBoost is above XGBOD by +0.016 {[}+0.009, +0.022{]}. With pretraining, they are close as well: the anomaly model of FlexTab, a semi-supervised detector, reaches 0.212, far above the six others. It leads selection by +0.144 {[}+0.121, +0.168{]} and stays slightly below TabPFN (\ensuremath{-}0.014 {[}\ensuremath{-}0.022, \ensuremath{-}0.007{]}). The lead of TabPFN, which is not tuned, remains when XGBOD gets the full normal sample and when every semi-supervised detector is tuned (Table B11). More labels widen it: from one to fifty labels, selection rises from 0.061 to 0.072 and TabPFN from 0.137 to 0.350 (Table B3). TabPFN and TabICL are also first by ROC-AUC and by recall at a 5\% false-positive rate, while the order of the other methods in Table B4 changes with the metric.

\begin{figure*}[t]
\centering
\includegraphics[width=\textwidth]{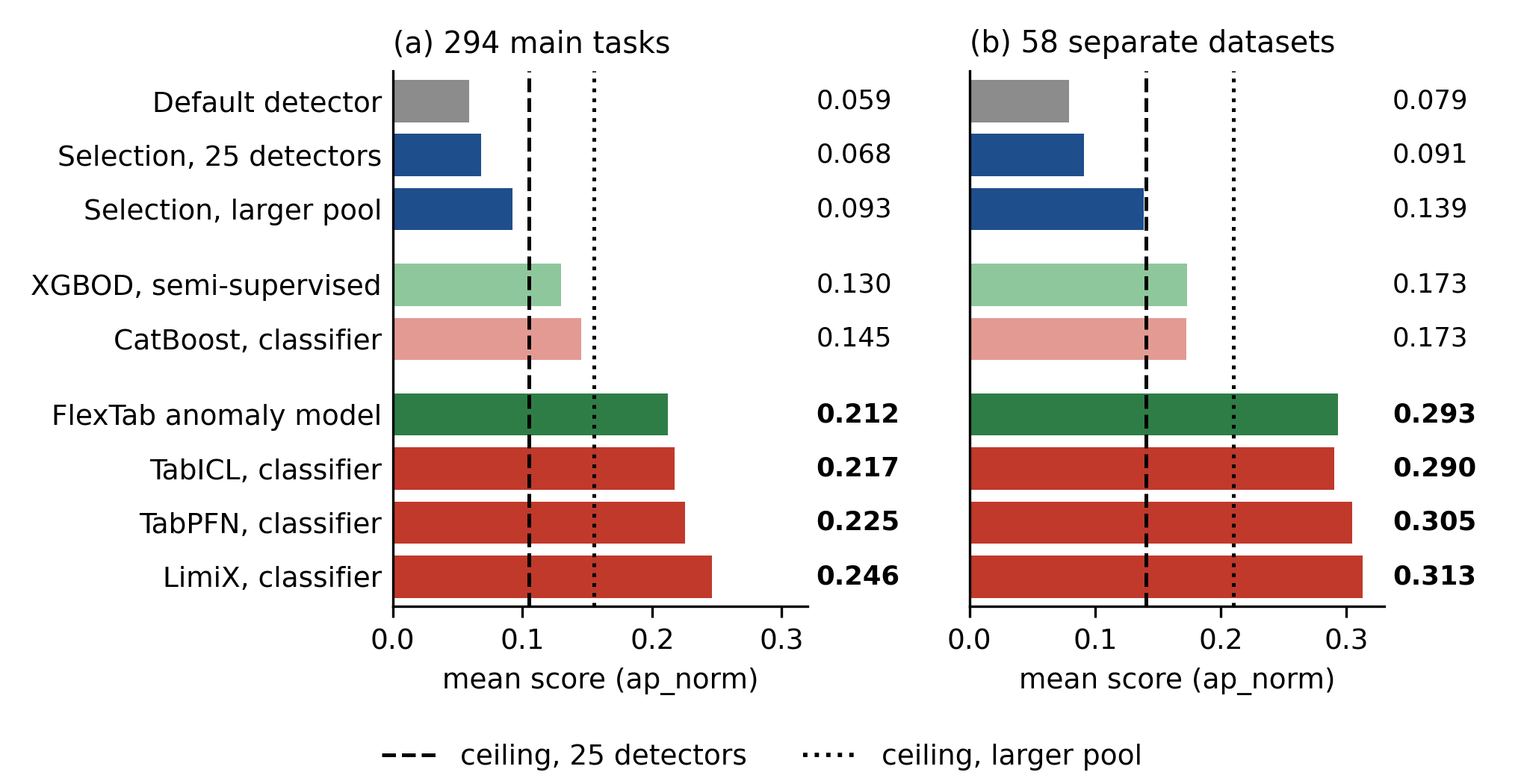}
\Description{Bar charts of the mean score of nine methods on the 294 main tasks and on the 58 separate datasets. In both, the default detector and selection stay left of the ceiling lines, XGBOD and CatBoost lie between the two ceilings, and the FlexTab anomaly model, TabICL, TabPFN and LimiX lie right of both.}
\caption{\textbf{Figure 2.} On both sets of tasks, among the methods shown, only the pretrained models pass both ceilings. Mean \(\mathrm{ap\_norm}\) with five labels at a 2\% anomaly rate, 10 repetitions (5 for FlexTab, and for LimiX in panel a). Without pretraining, the strongest semi-supervised detector and the strongest classifier are shown; Tables 1 and B16 give all methods with intervals. Green marks semi-supervised detectors and red marks classifiers; dark shades are pretrained (values in bold).}
\end{figure*}

\begin{table*}[t]
\centering
\caption{\textbf{Table 1.} Three ways to spend five random labels on the 294 main tasks: mean \(\mathrm{ap\_norm}\) at a 2\% anomaly rate, 10 repetitions, with differences and 95\% intervals from resampling the source families. LimiX and FlexTab have 5 repetitions and are compared on these. An empty cell marks a comparison that does not apply.}
\small\setlength{\tabcolsep}{4pt}%
\small
\setlength{\tabcolsep}{4pt}
\begin{tabularx}{\textwidth}{>{\hsize=1.499\hsize\raggedright\arraybackslash}X >{\hsize=0.534\hsize\raggedleft\arraybackslash}X >{\hsize=0.989\hsize\raggedleft\arraybackslash}X >{\hsize=0.989\hsize\raggedleft\arraybackslash}X >{\hsize=0.989\hsize\raggedleft\arraybackslash}X}
\toprule
Method & Mean & \ensuremath{-} selection & \ensuremath{-} ceiling & Tasks above the ceiling \\
\midrule
\emph{No training on the labels} & & & & \\
Default detector & 0.059 & \ensuremath{-}0.009\newline{\scriptsize {[}\ensuremath{-}0.014, \ensuremath{-}0.004{]}} & \ensuremath{-}0.046\newline{\scriptsize {[}\ensuremath{-}0.053, \ensuremath{-}0.040{]}} & 0\% \\
Selection & 0.068 & & \ensuremath{-}0.037\newline{\scriptsize {[}\ensuremath{-}0.041, \ensuremath{-}0.034{]}} & 0\% \\
ZEN, pretrained & 0.069 & +0.001\newline{\scriptsize {[}\ensuremath{-}0.009, +0.012{]}} & \ensuremath{-}0.036\newline{\scriptsize {[}\ensuremath{-}0.046, \ensuremath{-}0.025{]}} & 8\% \\
Ceiling & 0.105 & +0.037\newline{\scriptsize {[}+0.034, +0.041{]}} & & \\
\emph{Semi-supervised detectors without pretraining} & & & & \\
DevNet & 0.101 & +0.033\newline{\scriptsize {[}+0.021, +0.046{]}} & \ensuremath{-}0.004\newline{\scriptsize {[}\ensuremath{-}0.017, +0.009{]}} & 36\% \\
PReNet & 0.096 & +0.028\newline{\scriptsize {[}+0.018, +0.040{]}} & \ensuremath{-}0.009\newline{\scriptsize {[}\ensuremath{-}0.020, +0.002{]}} & 33\% \\
Deep SAD & 0.099 & +0.031\newline{\scriptsize {[}+0.020, +0.042{]}} & \ensuremath{-}0.006\newline{\scriptsize {[}\ensuremath{-}0.017, +0.004{]}} & 29\% \\
FEAWAD & 0.063 & \ensuremath{-}0.005\newline{\scriptsize {[}\ensuremath{-}0.016, +0.005{]}} & \ensuremath{-}0.042\newline{\scriptsize {[}\ensuremath{-}0.055, \ensuremath{-}0.030{]}} & 21\% \\
RoSAS & 0.112 & +0.044\newline{\scriptsize {[}+0.033, +0.056{]}} & +0.007\newline{\scriptsize {[}\ensuremath{-}0.005, +0.019{]}} & 39\% \\
XGBOD & 0.130 & +0.062\newline{\scriptsize {[}+0.050, +0.074{]}} & +0.024\newline{\scriptsize {[}+0.014, +0.036{]}} & 46\% \\
\emph{Classifiers without pretraining} & & & & \\
Logistic regression & 0.099 & +0.031\newline{\scriptsize {[}+0.018, +0.044{]}} & \ensuremath{-}0.006\newline{\scriptsize {[}\ensuremath{-}0.020, +0.008{]}} & 40\% \\
Random forest & 0.126 & +0.058\newline{\scriptsize {[}+0.043, +0.073{]}} & +0.021\newline{\scriptsize {[}+0.006, +0.036{]}} & 41\% \\
XGBoost & 0.122 & +0.054\newline{\scriptsize {[}+0.040, +0.069{]}} & +0.017\newline{\scriptsize {[}+0.004, +0.032{]}} & 46\% \\
CatBoost & 0.145 & +0.077\newline{\scriptsize {[}+0.062, +0.094{]}} & +0.040\newline{\scriptsize {[}+0.025, +0.056{]}} & 52\% \\
\emph{Pretrained classifiers} & & & & \\
TabICL & 0.217 & +0.149\newline{\scriptsize {[}+0.127, +0.173{]}} & +0.112\newline{\scriptsize {[}+0.091, +0.134{]}} & 67\% \\
TabPFN & 0.225 & +0.157\newline{\scriptsize {[}+0.134, +0.182{]}} & +0.120\newline{\scriptsize {[}+0.098, +0.143{]}} & 66\% \\
LimiX & 0.246 & +0.178\newline{\scriptsize {[}+0.153, +0.205{]}} & +0.141\newline{\scriptsize {[}+0.118, +0.167{]}} & 72\% \\
FlexTab, classifier & 0.215 & +0.146\newline{\scriptsize {[}+0.124, +0.171{]}} & +0.109\newline{\scriptsize {[}+0.088, +0.132{]}} & 72\% \\
\emph{Pretrained semi-supervised detector} & & & & \\
FlexTab, anomaly model & 0.212 & +0.144\newline{\scriptsize {[}+0.121, +0.168{]}} & +0.107\newline{\scriptsize {[}+0.086, +0.130{]}} & 67\% \\
\bottomrule
\end{tabularx}
\end{table*}

\subsection{Why selection stays behind}\label{42-why-selection-stays-behind}

\textbf{On average, one label for training is worth more than all labels for choosing.} Table 2 compares the two uses. To choose a detector we now use every label of the half that can be labeled, a median of 374 anomalies on the main tasks and 522 on the separate datasets, and pick the detector with the highest average precision on them. TabPFN trained on a single label scores higher on average, on the main tasks (exploratory) and on the 58 separate datasets, where the rule was set in advance. The gain is uneven. In the median task it is only 0.006, and it is found where the anomalies are easy to learn: on the 62 main tasks that a random forest can hardly learn from many labels (Section 4.3) it is zero, and on the 101 easiest it is 0.147. Against a choice in the larger pool, one label leads by less, and on the separate datasets the interval just includes zero; two labels lead clearly on both.

\begin{table}[tbp]
\centering
\caption{\textbf{Table 2.} What labels buy when they choose a detector and when they train TabPFN: mean \(\mathrm{ap\_norm}\) at a 2\% anomaly rate, and differences with 95\% intervals. Main tasks: 5 repetitions; separate datasets: 10.}
\small\setlength{\tabcolsep}{4pt}%
\setlength{\tabcolsep}{4pt}
\begin{tabularx}{\linewidth}{>{\hsize=1.217\hsize\raggedright\arraybackslash}X >{\hsize=0.891\hsize\raggedleft\arraybackslash}X >{\hsize=0.891\hsize\raggedleft\arraybackslash}X}
\toprule
Use of the labels & 294 main tasks & 58 separate datasets \\
\midrule
All labels, choose among 25 detectors & 0.081 & 0.111 \\
All labels, choose in the larger pool & 0.113 & 0.169 \\
One label, train TabPFN & 0.137 & 0.200 \\
Two labels, train TabPFN & 0.173 & 0.244 \\
Five labels, train TabPFN & 0.226 & 0.305 \\
\emph{One label, train \ensuremath{-} all labels, choose} & & \\
25 detectors & +0.057\newline{\scriptsize {[}+0.041, +0.074{]}} & +0.089\newline{\scriptsize {[}+0.049, +0.133{]}} \\
Larger pool & +0.024\newline{\scriptsize {[}+0.011, +0.038{]}} & +0.031\newline{\scriptsize {[}\ensuremath{-}0.001, +0.063{]}} \\
\emph{Two labels, train \ensuremath{-} all labels, choose} & & \\
25 detectors & +0.093\newline{\scriptsize {[}+0.074, +0.113{]}} & +0.133\newline{\scriptsize {[}+0.083, +0.186{]}} \\
Larger pool & +0.060\newline{\scriptsize {[}+0.045, +0.077{]}} & +0.075\newline{\scriptsize {[}+0.036, +0.119{]}} \\
\bottomrule
\end{tabularx}
\end{table}

\textbf{Most of the lead is beyond any choice.} The lead of TabPFN over five-label selection, 0.157, has three parts. Choosing with all labels would recover 0.013 of it, 8\%. A perfect choice, made in hindsight, would recover a further 0.024, 15\%. The remaining 0.120, 76\%, is out of reach for any way of choosing among the 25 detectors. In the larger pool the three parts are 16\%, 31\% and 53\% (interval of the last: 45\% to 59\%).

\textbf{A larger pool raises the ceiling but does not close the gap.} With the larger pool, selection reaches 0.093 and its ceiling 0.155. TabPFN exceeds this ceiling by 0.070 on average ({[}+0.052, +0.090{]}; median 0.009). A good detector often exists in the larger pool, but five labels find it only in part: selection stays 0.062 below what a perfect choice would give. Only about half of what the added detectors bring to the ceiling reaches selection (0.025 of 0.050). Other ways of using the labels to choose or weight detectors gain little (Appendix B.2). When the best of the 25 detectors is chosen on the other repetitions, which takes the luck out of the ceiling, it leads TabPFN by more than 0.02 on only 12 of the 294 tasks (Table B15).

\textbf{Task by task, TabPFN rarely loses to selection.} Compared with selection in the larger pool, TabPFN is higher by more than 0.02 on 71\% of the tasks, within 0.02 on 28\%, and lower on the few others, so it matches or beats selection on 98\% (Figure 3a). The share is 97\% with a margin of only 0.005, and 98\% on the 191 tasks where at least one of the two reaches 0.05; on 94\% of these, TabPFN is higher by more than 0.02. The ceiling of the larger pool is a harder opponent: TabPFN is more than 0.02 above it on 46\% of the tasks and more than 0.02 below it on 30\% (Table B2).

\textbf{Pretraining alone is not enough.} ZEN uses the same pretrained model without labels. It reaches 0.069 on the main tasks and 0.102 on the separate datasets, close to selection on both. TabPFN with five labels exceeds it by 0.156 ({[}+0.135, +0.179{]}) and 0.203 ({[}+0.139, +0.271{]}). On no dataset of either set is TabPFN more than 0.02 below ZEN. Adding ZEN to the candidates does not change the picture: with it as a 26th candidate, TabPFN leads five-label selection on the separate datasets by 0.190 ({[}+0.130, +0.254{]}).

\textbf{The lead remains when easy anomalies are kept.} The cleaning removes the easy anomalies, which detectors find best, so we repeat the comparison with these anomalies kept. TabPFN still matches or beats selection on 99\% of the tasks and leads the ceiling of the larger pool by 0.044 on average, against 0.070 when they are removed. Task by task, the two are then about even: the ceiling is higher by more than 0.02 on 41\% of the tasks and TabPFN on 40\% (Table B2). Random forest and XGBOD, however, then fall below the ceiling of the 25 detectors (Appendix B.4).

\subsection{Where the lead appears}\label{43-where-the-lead-appears}

The lead is not the same everywhere. It follows how well the anomalies of a table can be learned at all, which we measure by the ROC-AUC of a random forest that is trained with all labels instead of five (exploratory). Figure 3b shows the lead for four groups of tasks.

TabPFN is above selection in every group. It passes the ceiling clearly only where the random forest reaches 0.8 or more. On the 62 tasks below 0.7, where anomalies can hardly be learned even from many labels, five labels bring little with any option: selection reaches 0.014, XGBOD 0.020 and TabPFN 0.026, all below the ceiling of 0.039 (Table B6). The 101 tasks at 0.9 or more supply 81\% of the total lead over the ceiling; on the other tasks the mean lead is 0.034.

\begin{figure*}[t]
\centering
\includegraphics[width=\textwidth]{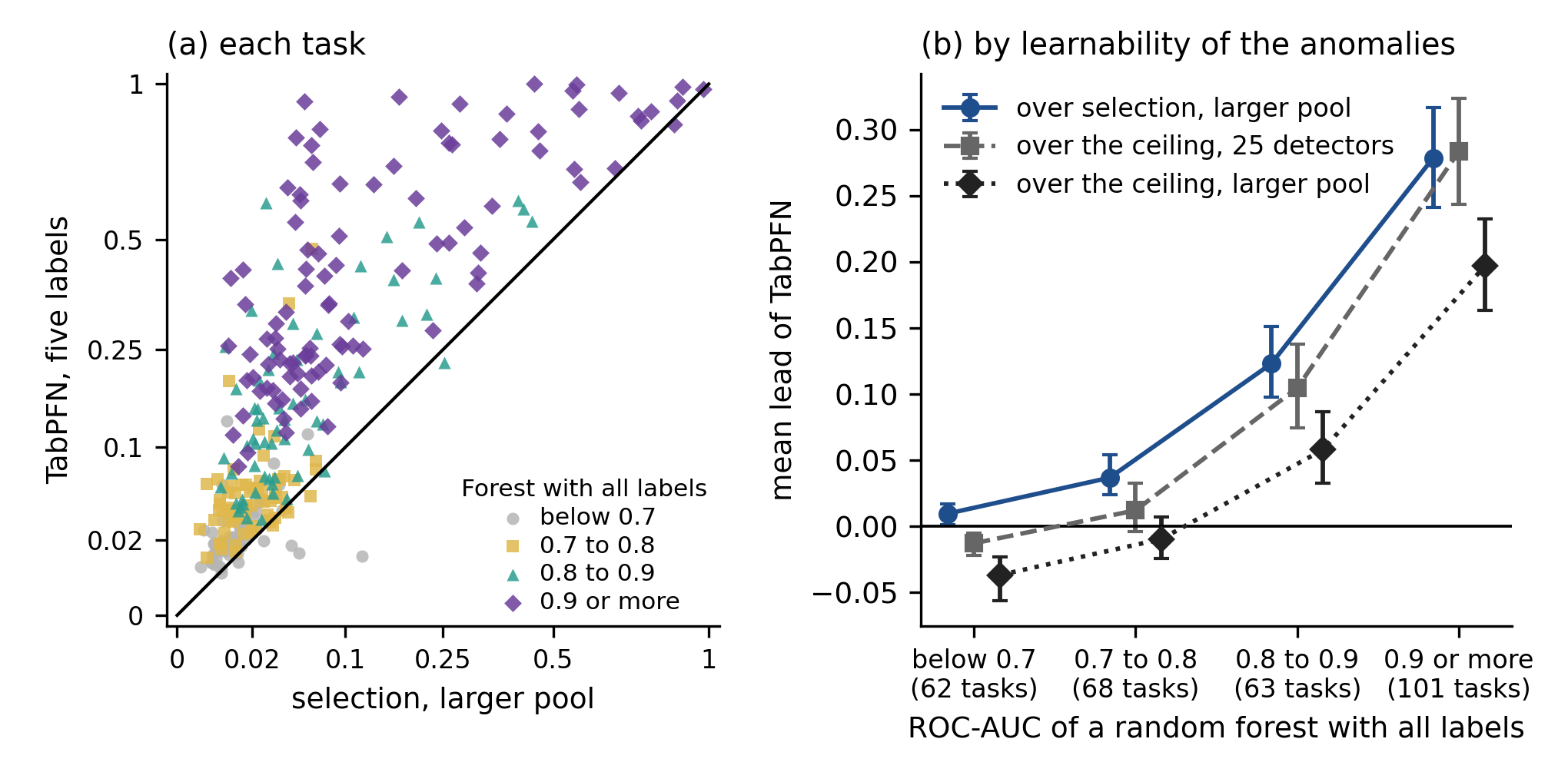}
\Description{Left: scatter plot with one point for each of the 294 tasks; TabPFN lies above selection in the larger pool on almost every task. Right: the lead of TabPFN over selection and over both ceilings for four groups of tasks; it grows from about zero to about 0.3 as the anomalies become easier to learn.}
\caption{\textbf{Figure 3.} Where TabPFN leads, on the 294 main tasks. (a) TabPFN against selection in the larger pool; each point is a task, and points above the line favor TabPFN (square-root axes). Color and shape show the ROC-AUC that a random forest reaches with all labels. (b) Mean lead of TabPFN over selection in the larger pool and over both ceilings, with 95\% intervals, for tasks grouped by the same ROC-AUC.}
\end{figure*}

\subsection{Known and new types of anomalies}\label{44-known-and-new-types-of-anomalies}

Five labels may show only one type of anomaly. We therefore take multi-class datasets, hold out two classes as anomalies and use all other classes as the normal data. After the same cleaning this gives 59 tasks in 19 source families; three of the families are made from images or text (Appendix B.7). The five labels come from one of the two classes. Each method is scored on that class (known), on the other class (new) and on both together (mixed: the anomalies are drawn at random from the two classes combined, so the larger class supplies more of them); then the two classes swap roles. Figure 4 shows the main methods, and Table B13 all of them with intervals.

\textbf{On the known type, training pays.} Every learner scores above the ceiling on average, with an interval above zero for all but FEAWAD, and the pretrained models are ahead of all others. LimiX scores highest, +0.036 {[}+0.017, +0.063{]} above TabPFN (exploratory).

\textbf{On the new type, learners without pretraining fall below the default detector,} by 0.058 to 0.136. All five pretrained models are level with it. For TabPFN and TabICL a loss of more than 0.02 is ruled out (Table 3). For LimiX (+0.022 {[}\ensuremath{-}0.025, +0.088{]}), the anomaly model of FlexTab (+0.013 {[}\ensuremath{-}0.026, +0.072{]}) and the classifier of FlexTab (\ensuremath{-}0.017 {[}\ensuremath{-}0.084, +0.059{]}) it is not. The labels matter here as well: with five normal records labeled as anomalies in their place, TabPFN scores 0.112 lower on the new type (Appendix B.7). A perfect choice in the larger pool would beat TabPFN here by 0.117; a perfect choice among the 25 detectors shows no clear difference from TabPFN.

No pretrained model is shown to lead the default detector on new types. ZEN, which uses no labels, is level with the default detector as well (\ensuremath{-}0.006 {[}\ensuremath{-}0.034, +0.026{]}) and with TabPFN (Table 3); on the known type and on the mix TabPFN leads it by 0.418 and 0.238. Against a stronger default from the larger pool, LOF with 3 neighbors, TabPFN and TabICL are level on average, but a loss of more than 0.02 is not ruled out (Table B15).

\begin{table}[tbp]
\centering
\caption{\textbf{Table 3.} TabPFN and TabICL on the new type: mean difference from each reference with 95\% intervals, 59 tasks in 19 source families.}
\small\setlength{\tabcolsep}{4pt}%
\setlength{\tabcolsep}{4pt}
\begin{tabularx}{\linewidth}{>{\hsize=1.098\hsize\raggedright\arraybackslash}X >{\hsize=0.951\hsize\raggedleft\arraybackslash}X >{\hsize=0.951\hsize\raggedleft\arraybackslash}X}
\toprule
Reference & TabPFN \ensuremath{-} reference & TabICL \ensuremath{-} reference \\
\midrule
Default detector & +0.032\newline{\scriptsize {[}\ensuremath{-}0.004, +0.083{]}} & +0.025\newline{\scriptsize {[}\ensuremath{-}0.012, +0.078{]}} \\
Stronger default, larger pool & +0.010\newline{\scriptsize {[}\ensuremath{-}0.033, +0.065{]}} & +0.003\newline{\scriptsize {[}\ensuremath{-}0.042, +0.059{]}} \\
ZEN, pretrained, no labels & +0.038\newline{\scriptsize {[}\ensuremath{-}0.002, +0.080{]}} & +0.031\newline{\scriptsize {[}\ensuremath{-}0.005, +0.072{]}} \\
Selection, larger pool & +0.025\newline{\scriptsize {[}\ensuremath{-}0.016, +0.082{]}} & +0.019\newline{\scriptsize {[}\ensuremath{-}0.025, +0.076{]}} \\
Ceiling, 25 detectors & \ensuremath{-}0.039\newline{\scriptsize {[}\ensuremath{-}0.077, +0.016{]}} & \ensuremath{-}0.046\newline{\scriptsize {[}\ensuremath{-}0.087, +0.011{]}} \\
Ceiling, larger pool & \ensuremath{-}0.117\newline{\scriptsize {[}\ensuremath{-}0.169, \ensuremath{-}0.054{]}} & \ensuremath{-}0.124\newline{\scriptsize {[}\ensuremath{-}0.179, \ensuremath{-}0.058{]}} \\
\bottomrule
\end{tabularx}
\end{table}

\textbf{On the mix, TabPFN, TabICL and LimiX lead clearly.} TabPFN passes the ceiling by 0.161 ({[}+0.105, +0.217{]}) and the ceiling of the larger pool by 0.091 ({[}+0.044, +0.148{]}), although the labels show only one of the types. It also scores higher than the anomaly model of FlexTab, by 0.027 ({[}+0.010, +0.044{]}). LimiX is level with TabPFN (+0.014 {[}\ensuremath{-}0.007, +0.038{]}).

\textbf{With a single class as the normal data, TabPFN also leads on new classes} (exploratory). In a second test, one class is the normal data, and the labels come from half of the other classes (45 tasks in 13 source families, 24 of the tasks made from images or text; Table B10). On the classes without labels, TabPFN exceeds the default detector by 0.151 ({[}+0.082, +0.237{]}) and the ceiling by 0.068 ({[}+0.005, +0.118{]}); random forest and logistic regression show no clear difference from the default detector. The two tests differ in their normal data and in how many classes are labeled, and we do not separate these two causes. That TabPFN is only level with the default detector is thus a result for one labeled type among many normal classes.

\begin{figure*}[t]
\centering
\includegraphics[width=\textwidth]{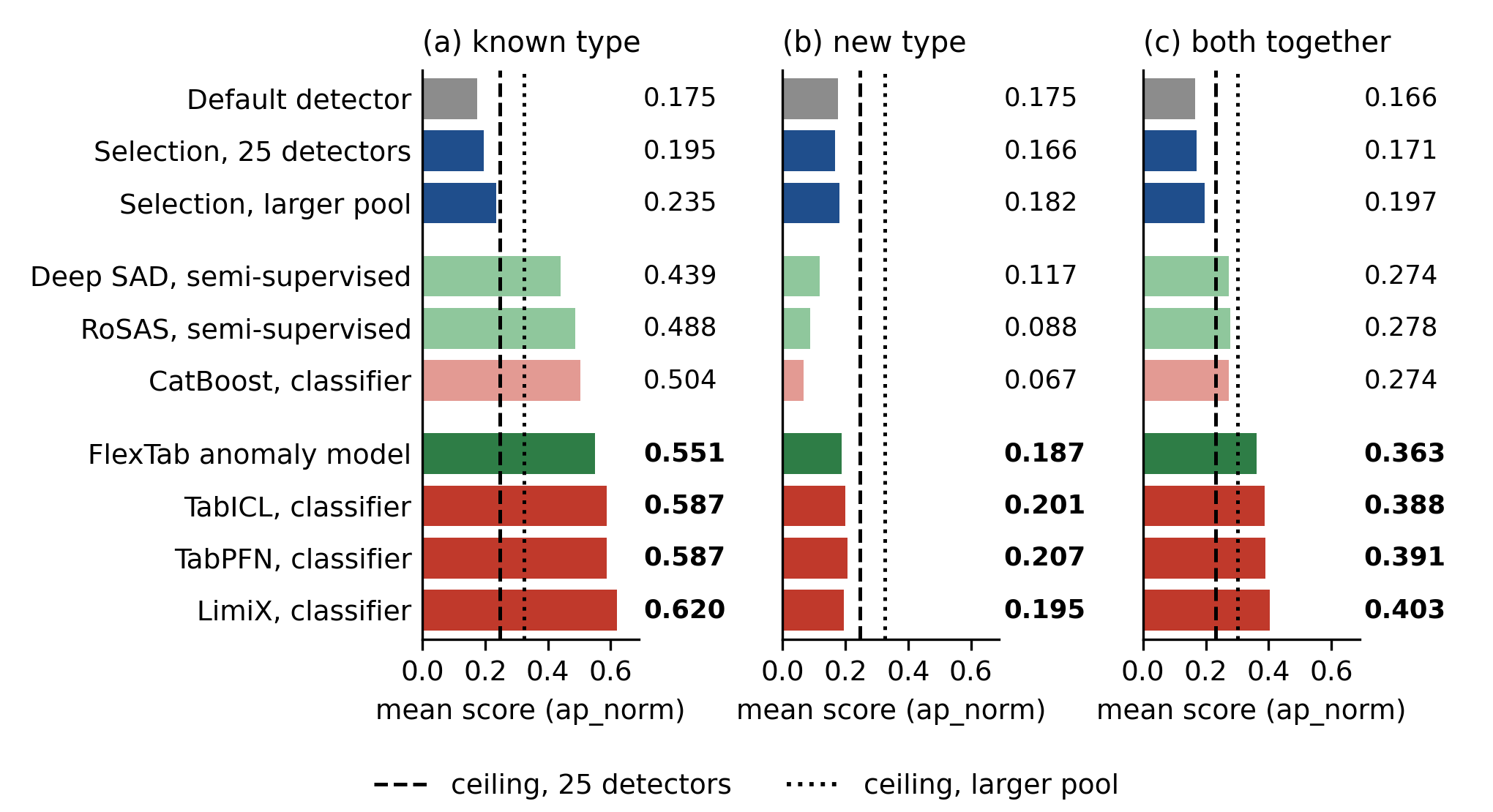}
\Description{Three bar charts of the mean score of ten methods on the known type, the new type and both together. On the known type all learners pass the ceilings. On the new type Deep SAD, RoSAS and CatBoost fall below the default detector, and the FlexTab anomaly model, TabICL, TabPFN and LimiX are slightly above it. On the mix only these four pass both ceilings.}
\caption{\textbf{Figure 4.} All learners shown pass both ceilings on the known type; on a new type, only the pretrained models among them stay level with the default detector. Five labels from one anomaly type, scored on that type, on another type, and on both together: mean \(\mathrm{ap\_norm}\) on 59 tasks, 2\% anomaly rate, 10 repetitions (5 for FlexTab and LimiX). Among the semi-supervised detectors without pretraining, Deep SAD is the strongest on the new type and RoSAS on the other two sets. Lines and colors as in Figure 2.}
\end{figure*}

\subsection{A separate test on genuine anomalies}\label{45-a-separate-test-on-genuine-anomalies}

We repeat the comparison on 58 other OddBench datasets whose labels name a failure, fault, fraud, attack, error, disease or another unwanted outcome. A language model judged twice, by written rules, whether a label names a genuine anomaly; Appendix B.8 lists every dataset with its label. The datasets, four success criteria and the settings were fixed before any method was scored on them.

The criteria asked TabPFN to lead selection, the ceiling and XGBOD, and TabICL and LimiX to lead selection. All four hold, and the three options rank as before (Figure 2b, Table B16); Table 2 gives the results with one and two labels. TabPFN leads selection by +0.214 {[}+0.150, +0.282{]}, the ceiling by +0.164 {[}+0.105, +0.229{]} and XGBOD by +0.131 {[}+0.087, +0.181{]}. On no dataset is it more than 0.02 below selection, even with the larger pool. It also exceeds the ceiling of that pool, by +0.095 {[}+0.047, +0.150{]} (Appendix B.7). Before scoring, 20 of the 58 datasets were marked because a column might give the label away; without them TabPFN still leads selection by 0.246 and the ceiling by 0.190. Without the 11 datasets whose label not every reader would call an anomaly, such as a failed sports action, the leads are 0.256 and 0.202 (Appendix B.8). LimiX is level with TabPFN here (0.313 against 0.305), and both models of FlexTab lead selection by about 0.2, so the result does not rest on one model.

The gain is again uneven: TabPFN is above the ceiling on 34 of the 58 datasets, and on 28 no method reaches 0.1 (Appendix B.8).

\subsection{Conditions closer to practice}\label{46-conditions-closer-to-practice}

\textbf{Labels from alerts.} Teams often obtain labels by reviewing the alerts of a detector. When anomalies make up 2\% of the reviewed data, reviews of 20 or of 50 alerts confirm a median of one anomaly, and half of the reviews of 20 find none; every method then falls back on the default detector. Averaged over all reviews, TabPFN stays above selection and is level with the ceiling of the larger pool (\ensuremath{-}0.013 {[}\ensuremath{-}0.026, +0.001{]}). From 50 reviewed alerts it is above that ceiling on average, by +0.020 {[}+0.004, +0.036{]} with 50 and by +0.047 {[}+0.030, +0.065{]} with 100, though not on most tasks (Table B9, Appendix B.5).

\textbf{Imperfect labels and normal data.} TabPFN stays above the ceiling with four of ten labels wrong, by 0.111, and with 5\% unlabeled anomalies in the normal data, by 0.079 (Table B8).

\textbf{Further checks.} The lead over the ceiling also holds at anomaly rates from 0.5\% to 10\%, on tables cut to a random half of their columns, on the 10 OddBench tasks alone, without the tasks that have possible leaks, and without those affected by rounding at storage (Appendices A, B.3, B.5 and B.6).

\section{Discussion}\label{5-discussion}

\textbf{Why training gains more.} More labels make the choice of a detector better, but they do not make the detectors better. A classifier uses the same labels as information about where the anomalies lie relative to the normal data, and one that is pretrained on many tables needs few examples here to draw that boundary. Pretraining without labels does not have this effect, as ZEN shows. We compare the pretrained classifiers as released; the effects of their pretraining and their architecture are not separated. FlexTab's anomaly model shows that a semi-supervised detector gains in the same way once it is pretrained; the pretrained classifiers TabPFN and LimiX still score higher on the main tasks.

\textbf{Do detectors still have a role?} Yes, at two points. They find the first anomalies, when there are no labels to train on. They also add information on new types of anomalies: adding the evidence of the default detector to the score of TabPFN helps there by 0.012 and costs 0.009 on the known type (Appendix B.7), so a team that expects mainly new types can run a detector beside the classifier at little cost. ZEN is no better than the default detector for this purpose in our tests.

\textbf{Practical guidance.}

\begin{itemize}
\tightlist
\item
  \emph{No confirmed anomalies yet:} deploy one strong default detector and review its alerts. At a 2\% anomaly rate, 50 alerts confirm a median of one anomaly and 100 alerts three; one confirmed case is already enough to start training (Table 2).
\item
  \emph{A few confirmed anomalies:} train a pretrained tabular classifier on them, on the original columns; detector scores as extra input columns lower the score of TabPFN (Appendix B.7). The weights of TabPFN 3.5 need a commercial license for production use \cite{ref77}, and those of LimiX and FlexTab are released for non-commercial use.
\item
  \emph{Before relying on it:} as further cases are confirmed, check that the classifier ranks them high, because on tables whose anomalies are hard to learn five labels bring little (Section 4.3).
\item
  \emph{If a pretrained classifier cannot be used} and the labels cover the anomaly types to be found, CatBoost scores highest among the classifiers without pretraining, ahead of a random forest. This ranking rests on five random labels and the cleaned tasks.
\end{itemize}

\textbf{Scope.} The advice holds for tables like those tested, whose anomalies a classifier can learn. Both filters on the tasks favor trained methods (Section 3.1); Section 4.2 gives the result with the easy anomalies kept. In most main tasks the anomalies are the smaller classes of a classification table. The new types are held-out classes, from 19 source families. Some of the public datasets may have been used in the development of the pretrained models, and the real tables on which FlexTab was pretrained are not public, so their overlap with our tasks is unknown; the advantage of TabPFN and TabICL holds on tables with half of the columns removed (Appendix B.6), and it is larger on tables from code repositories than on public classification suites, where such overlap is most likely (Appendix B.5).

\section{Conclusion}\label{6-conclusion}

A few confirmed anomalies can be used to select a detector, to guide a semi-supervised detector, or to train a classifier. The third use wins when the classifier is pretrained. On 294 cleaned tables, five labels give 0.068 by selection and 0.225 with TabPFN, while a perfect choice would give 0.105 among 25 detectors and 0.155 in a larger pool. One label used for training gives more on average than all labels used to choose among the 25 detectors. The 58 datasets with genuine anomalies show the same order. When the labels show a single type, no option is shown to beat a label-free detector on a new type: the pretrained models stay level with it, and all learners without pretraining fall below it. When normal data are available and the anomalies can be learned from examples, train a pretrained classifier on the confirmed cases. Research on choosing among fixed detectors should report the ceiling of its pool, because it shows how much a better choice could gain.

\section{Statements and Declarations}\label{statements-and-declarations}

\textbf{Funding.} No funding was received for conducting this study.

\textbf{Competing interests.} The authors have no competing interests to declare that are relevant to the content of this article.

\textbf{Ethics approval.} Not applicable: the study uses only public datasets and involves no human participants.

\textbf{Consent to participate and for publication.} Not applicable.

\textbf{Author contributions.} Both authors contributed equally to this work: study conception and design, benchmark construction, experiments, analysis and writing. Both authors read and approved the final manuscript.

\textbf{Data, material and code availability.} The cleaning tool is available at https://github.com/apartsin/adnorm under the MIT license. The code, the task lists, the rules set in advance and the per-task results are archived on Zenodo (https://doi.org/10.5281/zenodo.24318961). The source datasets are public and are not rehosted. The LimiX results were built with StableAI LimiX.

% The column that ends the body text usually breaks early because the references heading
% does not fit below it; under \flushbottom that slack becomes one tall blank band between
% two paragraphs. Let it sit at the column bottom instead.
\raggedbottom

\appendix
\section{The main tasks and their cleaning}\label{appendix-a-the-main-tasks-and-their-cleaning}

\textbf{From the candidates to the main tasks.} The sources are datasets of OvrBench and OddBench, two collections of MacrOData \cite{ref51}, that share no original source with any development task. The development tasks come from ADBench \cite{ref1}, the collection of Campos et al. \cite{ref2}, OvrBench and OddBench. OvrBench supplies 754 and OddBench 187 candidates. We leave out 241 datasets that were examined during development and 4 that share a source with one of them. A first screening then dropped whole datasets: those with too many easy anomalies, those too small, and copies. The remaining pool was cleaned with adnorm. Table A2 gives the count at each step. Only 10 OddBench datasets are left because 107 of the 187 were examined during development and most of the others are trivial or too small. Public collections re-host the same dataset under new names, so the data themselves were also compared with every development task and with each other: tasks that re-host a development dataset were excluded, and copies among the main tasks share one family in the bootstrap.

\textbf{The cleaning rules.} adnorm 0.2.0 rebuilds each task from its source table in the order of Table A1.

\begin{table*}[t]
\centering
\caption{\textbf{Table A1.} The cleaning steps and what each one reads.}
\small\setlength{\tabcolsep}{4pt}%
\setlength{\tabcolsep}{4pt}
\begin{tabularx}{\textwidth}{>{\hsize=0.687\hsize\raggedright\arraybackslash}X >{\hsize=0.540\hsize\raggedright\arraybackslash}X >{\hsize=1.773\hsize\raggedright\arraybackslash}X}
\toprule
Step & Reads & Rule \\
\midrule
Copies of normal records & normals & keep one of each \\
Contradictory labels & labels, normals & remove every anomaly identical to any normal record of the source \\
Repeated anomalies & labels & count each once \\
Split & normals & at most 6,000 normals, 60/20/20 into training, validation and test; copies of a record never fall into two parts \\
Easy anomalies & labels, normals & remove those that a threshold on one column, or on one axis of a PCA rotation, finds at a 5\% false-positive rate \\
Anomaly rate & labels & at most one half in the test set \\
Drop the task: too trivial & labels, normals & at least 90\% of the anomalies are easy, or one column or axis still separates the classes with a ROC-AUC of 0.95 or more \\
Drop the task: too small & labels, normals & fewer than 100 test anomalies or 800 held-out normals \\
\bottomrule
\end{tabularx}
\end{table*}

The labels decide which anomalies remain, and held-out normals set the threshold. No method sees that threshold or the removed anomalies, and no step reads a detector score. The cleaning changed 155 of the 294 main tasks and left 139 as they were. The findings hold on both parts: TabPFN exceeds selection by +0.143 {[}+0.114, +0.176{]} on the changed and by +0.173 {[}+0.137, +0.210{]} on the unchanged tasks, and the ceiling by +0.111 {[}+0.082, +0.142{]} and +0.131 {[}+0.098, +0.165{]}. As a check, ten tasks were rebuilt from their source tables; the mean score of every method agrees within 0.003.

\textbf{Rounding at storage.} The cleaned tasks are stored in single precision, which keeps about seven digits and so shortens long numbers such as time stamps. In 13 of the 294 main tasks and 6 of the 58 separate datasets, some records of different parts (training, validation and test), or some test anomalies, become equal in this way. In two more main tasks, one or two pairs of normal records in the same part become equal. In four tables (Sushi Shop Test, BLE RSSI, Blockchain Transaction and Process State), 29\% to 97\% of the test anomalies equal a normal record of training or validation; in the other 15 it is at most 2\%. No task of Section 4.4 is affected. The results are the same without the affected tables. On the remaining 281 main tasks TabPFN leads selection by +0.159 {[}+0.135, +0.184{]}, the ceiling by +0.122 {[}+0.099, +0.145{]} and the ceiling of the larger pool by +0.072 {[}+0.053, +0.092{]}. On the remaining 52 separate datasets it leads selection by +0.211 {[}+0.143, +0.284{]} and the ceiling by +0.161 {[}+0.098, +0.231{]}.

\begin{table}[tbp]
\centering
\caption{\textbf{Table A2.} From the candidates to the main tasks, by collection.}
\small\setlength{\tabcolsep}{4pt}%
\setlength{\tabcolsep}{4pt}
\begin{tabularx}{\linewidth}{>{\hsize=1.349\hsize\raggedright\arraybackslash}X >{\hsize=0.897\hsize\raggedleft\arraybackslash}X >{\hsize=0.897\hsize\raggedleft\arraybackslash}X >{\hsize=0.856\hsize\raggedleft\arraybackslash}X}
\toprule
Step & OvrBench & OddBench & Together \\
\midrule
Candidates & 754 & 187 & 941 \\
Examined during development, or same source as such a dataset & 138 & 107 & 245 \\
First screening: at least 90\% of the anomalies easy & 81 & 28 & 109 \\
First screening: too few normals or anomalies, or a copy & 195 & 35 & 230 \\
Data shared with the development data & 28 & 1 & 29 \\
\textbf{Pool} & 312 & 16 & 328 \\
After cleaning: too trivial & 17 & 4 & 21 \\
After cleaning: too small & 10 & 2 & 12 \\
Memory limit in the check for trivial tasks & 1 & 0 & 1 \\
\textbf{Main tasks} & 284 & 10 & 294 \\
\bottomrule
\end{tabularx}
\end{table}

\textbf{The metric.} Records with tied scores count as one threshold step in average precision. Averages over tasks weight every task equally. Weighting every source family equally instead raises each mean by at most 0.008 and leaves TabICL and TabPFN first among the methods with ten repetitions.

\section{Methods and supporting results}\label{appendix-b-methods-and-supporting-results}

In the tables of this appendix, D is the default detector, \(O_S\) the ceiling of the 25 detectors, LR logistic regression and RF random forest.

\subsection{Methods and protocol}\label{b1-methods-and-protocol}

\textbf{Settings of the learners.} Before every detector and every learner the features are standardized with the mean and standard deviation of the training normals; logistic regression and random forest use balanced class weights, and XGBoost weights each anomaly by the ratio of normals to anomalies. Random forest has 200 trees; XGBoost, also inside XGBOD, has 200 trees of depth 4 with a learning rate of 0.1 and row subsampling of 0.9. Logistic regression may take up to 2,000 iterations. All other settings follow the defaults of scikit-learn and XGBoost. TabPFN 3.5 is checkpoint tabpfn-v3.5-20260909, the default of the tabpfn package 9.2.0; it handles more than 500 features by giving each ensemble member a random 500-feature subset. TabICL is checkpoint tabicl-classifier-v2-20260212 of package 2.2.1; on the 10 main tasks with more than 500 features it gets one fixed random subset of 500. CatBoost uses the defaults of its library with balanced class weights. LimiX is checkpoint LimiX-2-1016 of package ldm-limix 2.0.0, with its default classification settings without retrieval. FlexTab is the code of commit 7a34efa with the released weights, at its default settings. Its classifier gets the same input as TabPFN and keeps at most 499 features; its anomaly model keeps at most 250. We mark the training normals as normal for the anomaly model, as in our protocol; as released, it treats them as unlabeled.

\textbf{Settings of the detectors.} The 25 candidates are LOF with 3, 10, 20, 35, 100 and 200 neighbors, KNN with 3, 5, 10, 35, 100 and 200 neighbors, HBOS with 5, 10, 20 and 50 bins, PCA with 30\%, 50\%, 70\% and 90\% of the variance, Isolation Forest with 100 trees, CBLOF with 8 clusters, LODA with 10 bins, ECOD and COPOD. Everything else follows the defaults of PyOD. The deep semi-supervised detectors run from the DeepOD library on up to 2,000 training normals. XGBOD needs detector scores of records that the detectors were not trained on. Its normal class is therefore half of the validation normals, which is fewer records than the other methods get. Appendix B.6 also gives it the full sample.

\textbf{ZEN} is run with the released code of commit c98975e in its setting for clean normal data: distances to the 50 nearest training normals in blocks 20 to 23 of the network, averaged over five random halves of the columns and all columns. Tables with more than 200 columns are cut to 200 random ones, as in that code. The code was released for TabPFN 3; we adapted its input step to version 3.5. On eight ADBench datasets with the split of its authors, the mean ROC-AUC differs from the published one by 0.002.

\textbf{All labels for choosing.} For Table 2, a detector is chosen by its average precision on the whole labeling pool, with all its anomalies and normals. TabPFN with one, two or three labels gets the first labels of the same five.

\textbf{The ceiling.} For each of the ten draws of an evaluation set, \(O_S\) takes the highest score that any of the 25 detectors reaches on that draw; these values are then averaged like every other score.

\textbf{Size of the evaluation sets.} At the 2\% rate an evaluation set holds 200 to 600 normals (median 600) and 4 to 12 anomalies (median 12, lower quartile 8). A random ranking scores 0.011 on sets of this size, by simulation. The standard error over repetitions of the difference between TabPFN and selection is 0.013 on the median task.

\textbf{Labels.} Labels are drawn only from the half of the test records that can be labeled, the labeling pool, in three modes: random labels; labels from alerts, the pool anomalies among the default detector's top 20 or 50 alerts; and missed incidents, five pool anomalies from the lower half of the default's ranking. For the 2\% labeling pool of Table B9, the anomalies of the pool are first cut at random to 2\% of it, and the labels are those among the top 20, 50 or 100 alerts. For contamination, unlabeled pool anomalies are added to the training normals, and all 25 detectors and all learners are trained on the contaminated normals.

\textbf{Statistics.} Per task, results are averaged over repetitions, and differences are computed on matched repetitions. Every 95\% interval comes from 10,000 bootstrap resamples of the source families. Each interval stands for its own comparison, without adjustment for the number of comparisons.

\textbf{Running time.} On 49 tasks of the pool, one fit with scoring takes a median of 1.5 seconds for TabPFN on an RTX 4090 GPU (longest 23 seconds, for 3,072 columns). On one CPU thread, random forest takes 0.3 seconds, XGBOD 0.1 seconds once the detector scores exist, and training and scoring all 25 detectors 3.1 seconds.

\subsection{The main comparison in full}\label{b2-the-main-comparison-in-full}

\textbf{Larger pools of detectors.} The larger pool adds three groups to the 25 detectors, up to 85 candidates in all:

\begin{itemize}
\tightlist
\item
  ten deep detectors: a plain and a variational autoencoder, MCM \cite{ref79}, NeuTraL \cite{ref80}, LUNAR \cite{ref81}, Deep SVDD \cite{ref82}, ICL \cite{ref83}, DIF \cite{ref84}, RCA \cite{ref85} and SLAD \cite{ref86};
\item
  a wider grid of up to 48: 47 further settings of classical detectors (Isolation Forest 6, LOF 5, KNN 11, HBOS 3, PCA 4, CBLOF 6, LODA 4, Gaussian mixtures with 1 to 16 components 5, and one each of the minimum covariance determinant, kernel density estimation and the nearest-neighbor ensemble INNE) and DTE \cite{ref73}, a diffusion-based detector;
\item
  two zero-shot detectors, which are pretrained and see no training on the task: FoMo-0D \cite{ref37} and OutFormer \cite{ref38}.
\end{itemize}

Except for the zero-shot detectors, every detector learns from the same training normals, with settings fixed in advance. A detector that cannot be fitted on a task is left out there. In Tables B1 and B2 selection ranks each labeled anomaly among the normals of the labeling pool, and not among the validation normals, for which some of the further detectors have no scores. For the 25 detectors the two versions agree to within 0.001.

\begin{table*}[t]
\centering
\caption{\textbf{Table B1.} Selection with five labels and its ceiling by candidate pool, 294 tasks, 2\% anomaly rate, 10 repetitions.}
\small\setlength{\tabcolsep}{4pt}%
\footnotesize
\setlength{\tabcolsep}{4pt}
\begin{tabularx}{\textwidth}{>{\hsize=1.236\hsize\raggedright\arraybackslash}X >{\hsize=0.799\hsize\raggedleft\arraybackslash}X >{\hsize=1.068\hsize\raggedleft\arraybackslash}X >{\hsize=0.888\hsize\raggedleft\arraybackslash}X >{\hsize=1.066\hsize\raggedright\arraybackslash}X >{\hsize=0.996\hsize\raggedright\arraybackslash}X >{\hsize=0.947\hsize\raggedleft\arraybackslash}X}
\toprule
Candidates & Median count & Selection & Ceiling & TabPFN \ensuremath{-} selection & TabPFN \ensuremath{-} ceiling & TabPFN above ceiling \\
\midrule
Main pool & 25 & 0.068 & 0.105 & +0.157\newline{\scriptsize {[}+0.134, +0.182{]}} & +0.120\newline{\scriptsize {[}+0.098, +0.143{]}} & 66\% \\
+ ten deep detectors & 35 & 0.076 & 0.130 & +0.149\newline{\scriptsize {[}+0.127, +0.173{]}} & +0.096\newline{\scriptsize {[}+0.075, +0.117{]}} & 60\% \\
+ wider grid of classical settings & 72 & 0.083 & 0.131 & +0.143\newline{\scriptsize {[}+0.121, +0.166{]}} & +0.094\newline{\scriptsize {[}+0.074, +0.116{]}} & 60\% \\
+ two zero-shot detectors & 27 & 0.079 & 0.121 & +0.146\newline{\scriptsize {[}+0.125, +0.169{]}} & +0.104\newline{\scriptsize {[}+0.084, +0.126{]}} & 64\% \\
All & 84 & 0.093 & 0.155 & +0.133\newline{\scriptsize {[}+0.113, +0.155{]}} & +0.070\newline{\scriptsize {[}+0.052, +0.090{]}} & 55\% \\
\bottomrule
\end{tabularx}
\end{table*}

\begin{table*}[t]
\centering
\caption{\textbf{Table B2.} Share of the tasks on which TabPFN scores lower, equal within a margin, or higher: the 294 main tasks and, in the last rows, the 293 tasks with the easy anomalies kept.}
\small\setlength{\tabcolsep}{4pt}%
\small
\setlength{\tabcolsep}{4pt}
\begin{tabularx}{\textwidth}{>{\hsize=1.696\hsize\raggedright\arraybackslash}X >{\hsize=0.571\hsize\raggedleft\arraybackslash}X >{\hsize=0.772\hsize\raggedleft\arraybackslash}X >{\hsize=1.150\hsize\raggedleft\arraybackslash}X >{\hsize=0.811\hsize\raggedleft\arraybackslash}X}
\toprule
Compared with & Margin & TabPFN lower & Equal within the margin & TabPFN higher \\
\midrule
Selection, 25 detectors & 0.005 & 2.4\% & 8.8\% & 88.8\% \\
Selection, 25 detectors & 0.02 & 0.7\% & 28.9\% & 70.4\% \\
Selection, larger pool & 0.005 & 2.7\% & 8.2\% & 89.1\% \\
Selection, larger pool & 0.02 & 1.7\% & 27.6\% & 70.7\% \\
Ceiling, 25 detectors & 0.005 & 26.5\% & 10.2\% & 63.3\% \\
Ceiling, 25 detectors & 0.02 & 12.2\% & 32.3\% & 55.4\% \\
Ceiling, larger pool & 0.005 & 42.9\% & 4.1\% & 53.1\% \\
Ceiling, larger pool & 0.02 & 29.6\% & 24.8\% & 45.6\% \\
Easy anomalies kept: selection, larger pool & 0.02 & 1.0\% & 26.6\% & 72.4\% \\
Easy anomalies kept: ceiling, larger pool & 0.02 & 40.6\% & 19.5\% & 39.9\% \\
\bottomrule
\end{tabularx}
\end{table*}

\textbf{Task by task.} Table B2 gives the shares of the tasks for two margins. At a margin of 0.02 the 95\% interval of the share on which TabPFN matches or beats selection in the larger pool is 96\% to 100\%. The gain is uneven: over selection among 25 detectors it is below 0.015 on a quarter of the tasks and above 0.220 on another quarter, and over their ceiling the median gain, 0.035, is much smaller than the mean. Over the ceiling of the larger pool it is 0.009. Only the pretrained models and, by 0.001, CatBoost are above the ceiling of the 25 detectors on the median task.

\textbf{Label budget.} TabPFN passes the ceiling on average with one label, XGBOD with three and random forest with five (Table B3). The ceiling of the larger pool, 0.155, is passed by TabPFN with two labels (+0.019 {[}+0.004, +0.035{]}) and by random forest and XGBOD with 20. Without pretraining, two labels for XGBOD (+0.011 {[}+0.001, +0.021{]}) or three for random forest (+0.022 {[}+0.009, +0.035{]}) already score higher on average than all labels used to choose among the 25 detectors (exploratory).

\begin{table*}[t]
\centering
\caption{\textbf{Table B3.} Mean \(\mathrm{ap\_norm}\) by number of labels, 294 tasks, 2\% anomaly rate, 5 repetitions.}
\small\setlength{\tabcolsep}{4pt}%
\scriptsize
\setlength{\tabcolsep}{3pt}
\begin{tabularx}{\textwidth}{>{\hsize=0.864\hsize\raggedleft\arraybackslash}X >{\hsize=0.728\hsize\raggedleft\arraybackslash}X >{\hsize=1.155\hsize\raggedleft\arraybackslash}X >{\hsize=1.000\hsize\raggedleft\arraybackslash}X >{\hsize=0.728\hsize\raggedleft\arraybackslash}X >{\hsize=0.728\hsize\raggedleft\arraybackslash}X >{\hsize=1.039\hsize\raggedleft\arraybackslash}X >{\hsize=0.922\hsize\raggedleft\arraybackslash}X >{\hsize=0.980\hsize\raggedleft\arraybackslash}X >{\hsize=1.856\hsize\raggedright\arraybackslash}X}
\toprule
Labels & D & Selection & \(O_S\) & LR & RF & XGBoost & XGBOD & TabPFN & TabPFN \ensuremath{-} \(O_S\) \\
\midrule
1 & 0.059 & 0.061 & 0.105 & 0.065 & 0.050 & 0.056 & 0.059 & 0.137 & +0.032\newline{\scriptsize {[}+0.017, +0.048{]}} \\
2 & 0.059 & 0.065 & 0.105 & 0.082 & 0.083 & 0.082 & 0.092 & 0.173 & +0.068\newline{\scriptsize {[}+0.051, +0.088{]}} \\
3 & 0.059 & 0.066 & 0.105 & 0.090 & 0.102 & 0.099 & 0.111 & 0.196 & +0.090\newline{\scriptsize {[}+0.070, +0.112{]}} \\
5 & 0.059 & 0.068 & 0.105 & 0.099 & 0.127 & 0.125 & 0.131 & 0.226 & +0.121\newline{\scriptsize {[}+0.098, +0.145{]}} \\
10 & 0.059 & 0.069 & 0.105 & 0.112 & 0.163 & 0.161 & 0.165 & 0.272 & +0.167\newline{\scriptsize {[}+0.141, +0.194{]}} \\
20 & 0.059 & 0.071 & 0.105 & 0.123 & 0.195 & 0.198 & 0.195 & 0.308 & +0.203\newline{\scriptsize {[}+0.175, +0.232{]}} \\
50 & 0.059 & 0.072 & 0.105 & 0.137 & 0.239 & 0.246 & 0.232 & 0.350 & +0.245\newline{\scriptsize {[}+0.215, +0.277{]}} \\
\bottomrule
\end{tabularx}
\end{table*}

\textbf{Other metrics.} Table B4 gives the methods with ten repetitions, except CatBoost, under ROC-AUC and under recall at a 5\% false-positive rate, whose threshold is set on validation normals. TabPFN and TabICL are first under both. CatBoost reaches a ROC-AUC of 0.697 and a recall of 0.263.

\begin{table*}[t]
\centering
\caption{\textbf{Table B4.} The main comparison under two further metrics, with paired differences from selection (exploratory; 10 repetitions). An empty cell marks a comparison that does not apply.}
\small\setlength{\tabcolsep}{4pt}%
\small
\setlength{\tabcolsep}{4pt}
\begin{tabularx}{\textwidth}{>{\hsize=1.010\hsize\raggedright\arraybackslash}X >{\hsize=0.763\hsize\raggedleft\arraybackslash}X >{\hsize=1.036\hsize\raggedright\arraybackslash}X >{\hsize=1.155\hsize\raggedleft\arraybackslash}X >{\hsize=1.036\hsize\raggedright\arraybackslash}X}
\toprule
Method & ROC-AUC & \ensuremath{-} selection & Recall at 5\% false positives & \ensuremath{-} selection \\
\midrule
Default detector D & 0.602 & \ensuremath{-}0.045\newline{\scriptsize {[}\ensuremath{-}0.055, \ensuremath{-}0.035{]}} & 0.137 & \ensuremath{-}0.022\newline{\scriptsize {[}\ensuremath{-}0.032, \ensuremath{-}0.012{]}} \\
Label-based selection & 0.647 & & 0.159 & \\
DevNet & 0.660 & +0.013\newline{\scriptsize {[}+0.001, +0.025{]}} & 0.218 & +0.059\newline{\scriptsize {[}+0.041, +0.077{]}} \\
PReNet & 0.566 & \ensuremath{-}0.082\newline{\scriptsize {[}\ensuremath{-}0.093, \ensuremath{-}0.071{]}} & 0.181 & +0.022\newline{\scriptsize {[}+0.007, +0.036{]}} \\
Deep SAD & 0.602 & \ensuremath{-}0.045\newline{\scriptsize {[}\ensuremath{-}0.055, \ensuremath{-}0.036{]}} & 0.177 & +0.017\newline{\scriptsize {[}+0.004, +0.031{]}} \\
FEAWAD & 0.628 & \ensuremath{-}0.020\newline{\scriptsize {[}\ensuremath{-}0.032, \ensuremath{-}0.007{]}} & 0.157 & \ensuremath{-}0.003\newline{\scriptsize {[}\ensuremath{-}0.020, +0.014{]}} \\
RoSAS & 0.656 & +0.008\newline{\scriptsize {[}\ensuremath{-}0.003, +0.020{]}} & 0.227 & +0.068\newline{\scriptsize {[}+0.052, +0.084{]}} \\
XGBOD & 0.676 & +0.029\newline{\scriptsize {[}+0.020, +0.038{]}} & 0.259 & +0.100\newline{\scriptsize {[}+0.084, +0.116{]}} \\
Logistic regression & 0.677 & +0.029\newline{\scriptsize {[}+0.016, +0.043{]}} & 0.220 & +0.060\newline{\scriptsize {[}+0.041, +0.079{]}} \\
Random forest & 0.632 & \ensuremath{-}0.015\newline{\scriptsize {[}\ensuremath{-}0.026, \ensuremath{-}0.004{]}} & 0.235 & +0.076\newline{\scriptsize {[}+0.058, +0.095{]}} \\
XGBoost & 0.651 & +0.004\newline{\scriptsize {[}\ensuremath{-}0.007, +0.015{]}} & 0.230 & +0.071\newline{\scriptsize {[}+0.053, +0.090{]}} \\
TabICL & 0.753 & +0.106\newline{\scriptsize {[}+0.096, +0.116{]}} & 0.348 & +0.189\newline{\scriptsize {[}+0.167, +0.212{]}} \\
TabPFN & 0.761 & +0.114\newline{\scriptsize {[}+0.103, +0.125{]}} & 0.357 & +0.198\newline{\scriptsize {[}+0.174, +0.222{]}} \\
\bottomrule
\end{tabularx}
\end{table*}

\textbf{Other ways to choose} (exploratory). Weighting the detectors by the labels gives 0.068 and ranking them by the average precision of the labels 0.072, against 0.068 for selection. The best of eight such rules reaches 0.072 with five labels and 0.075 with ten; all stay below the ceiling. These values use 30 repetitions. Three selectors that use no labels, only the agreement among the detectors, reach at most 0.025, below the default detector. Three further label-free selectors were run on the 139 tasks that the cleaning left unchanged; they reach 0.060 to 0.070 there, against 0.072 for the default detector.

\subsection{Anomaly rate, difficulty and learnability}\label{b3-anomaly-rate-difficulty-and-learnability}

\begin{table*}[t]
\centering
\caption{\textbf{Table B5.} The comparison at four anomaly rates (10 repetitions). Native: the rate of the cleaned test set, at most one half.}
\small\setlength{\tabcolsep}{4pt}%
\scriptsize
\setlength{\tabcolsep}{3pt}
\begin{tabularx}{\textwidth}{>{\hsize=1.187\hsize\raggedright\arraybackslash}X >{\hsize=0.770\hsize\raggedleft\arraybackslash}X >{\hsize=0.731\hsize\raggedleft\arraybackslash}X >{\hsize=1.160\hsize\raggedleft\arraybackslash}X >{\hsize=1.004\hsize\raggedleft\arraybackslash}X >{\hsize=0.731\hsize\raggedleft\arraybackslash}X >{\hsize=0.731\hsize\raggedleft\arraybackslash}X >{\hsize=0.926\hsize\raggedleft\arraybackslash}X >{\hsize=0.984\hsize\raggedleft\arraybackslash}X >{\hsize=1.776\hsize\raggedright\arraybackslash}X}
\toprule
Anomaly rate & Tasks & D & Selection & \(O_S\) & LR & RF & XGBOD & TabPFN & TabPFN \ensuremath{-} \(O_S\) \\
\midrule
0.5\% & 251 & 0.040 & 0.043 & 0.085 & 0.071 & 0.094 & 0.094 & 0.166 & +0.081\newline{\scriptsize {[}+0.060, +0.103{]}} \\
2\% & 294 & 0.059 & 0.068 & 0.105 & 0.099 & 0.126 & 0.130 & 0.225 & +0.120\newline{\scriptsize {[}+0.098, +0.143{]}} \\
10\% & 292 & 0.103 & 0.129 & 0.169 & 0.177 & 0.179 & 0.211 & 0.331 & +0.162\newline{\scriptsize {[}+0.139, +0.187{]}} \\
native & 294 & 0.167 & 0.220 & 0.284 & 0.295 & 0.235 & 0.324 & 0.463 & +0.179\newline{\scriptsize {[}+0.156, +0.203{]}} \\
\bottomrule
\end{tabularx}
\end{table*}

\begin{table*}[t]
\centering
\caption{\textbf{Table B6.} The main tasks and the separate test by how well the anomalies can be learned: ROC-AUC of a random forest trained with all labels (5-fold cross-validation on up to 800 normals and 800 anomalies of the cleaned task; exploratory). With shuffled labels the same measure gives 0.51 on average. The groups of the separate test are not compared with the larger pool.}
\small\setlength{\tabcolsep}{4pt}%
\footnotesize
\setlength{\tabcolsep}{4pt}
\begin{tabularx}{\textwidth}{>{\hsize=1.105\hsize\raggedright\arraybackslash}X >{\hsize=0.709\hsize\raggedleft\arraybackslash}X >{\hsize=0.906\hsize\raggedleft\arraybackslash}X >{\hsize=1.052\hsize\raggedright\arraybackslash}X >{\hsize=1.186\hsize\raggedright\arraybackslash}X >{\hsize=0.992\hsize\raggedright\arraybackslash}X >{\hsize=1.050\hsize\raggedright\arraybackslash}X}
\toprule
ROC-AUC with all labels & Tasks & TabPFN & TabPFN \ensuremath{-} selection & TabPFN \ensuremath{-} selection, larger pool & TabPFN \ensuremath{-} \(O_S\) & TabPFN \ensuremath{-} ceiling, larger pool \\
\midrule
Main tasks, below 0.7 & 62 & 0.026 & +0.012\newline{\scriptsize {[}+0.007, +0.018{]}} & +0.010\newline{\scriptsize {[}+0.001, +0.017{]}} & \ensuremath{-}0.013\newline{\scriptsize {[}\ensuremath{-}0.022, \ensuremath{-}0.005{]}} & \ensuremath{-}0.037\newline{\scriptsize {[}\ensuremath{-}0.056, \ensuremath{-}0.023{]}} \\
Main tasks, 0.7 to 0.8 & 68 & 0.059 & +0.038\newline{\scriptsize {[}+0.024, +0.058{]}} & +0.037\newline{\scriptsize {[}+0.024, +0.054{]}} & +0.012\newline{\scriptsize {[}\ensuremath{-}0.004, +0.032{]}} & \ensuremath{-}0.010\newline{\scriptsize {[}\ensuremath{-}0.025, +0.007{]}} \\
Main tasks, 0.8 to 0.9 & 63 & 0.198 & +0.143\newline{\scriptsize {[}+0.112, +0.177{]}} & +0.123\newline{\scriptsize {[}+0.098, +0.151{]}} & +0.105\newline{\scriptsize {[}+0.075, +0.138{]}} & +0.058\newline{\scriptsize {[}+0.033, +0.087{]}} \\
Main tasks, 0.9 or more & 101 & 0.476 & +0.336\newline{\scriptsize {[}+0.293, +0.378{]}} & +0.279\newline{\scriptsize {[}+0.241, +0.317{]}} & +0.284\newline{\scriptsize {[}+0.244, +0.324{]}} & +0.197\newline{\scriptsize {[}+0.163, +0.233{]}} \\
Separate test, below 0.7 & 10 & 0.016 & +0.005\newline{\scriptsize {[}+0.001, +0.009{]}} & & \ensuremath{-}0.017\newline{\scriptsize {[}\ensuremath{-}0.021, \ensuremath{-}0.014{]}} & \\
Separate test, 0.7 to 0.8 & 14 & 0.087 & +0.057\newline{\scriptsize {[}+0.015, +0.132{]}} & & +0.025\newline{\scriptsize {[}\ensuremath{-}0.012, +0.088{]}} & \\
Separate test, 0.8 to 0.9 & 11 & 0.113 & +0.076\newline{\scriptsize {[}+0.042, +0.113{]}} & & +0.037\newline{\scriptsize {[}+0.006, +0.070{]}} & \\
Separate test, 0.9 or more & 23 & 0.654 & +0.466\newline{\scriptsize {[}+0.374, +0.560{]}} & & +0.389\newline{\scriptsize {[}+0.294, +0.490{]}} & \\
\bottomrule
\end{tabularx}
\end{table*}

TabPFN is above the ceiling on average at every anomaly rate (Table B5). Table B6 gives the groups behind Figure 3b: the lead over the ceiling grows with how well the anomalies can be learned. A single feature with a threshold placed by labels can still work on some tasks, because the cleaning sets its threshold on normal records only. On the 134 tasks where no single feature reaches a ROC-AUC of 0.7, TabPFN exceeds the ceiling by 0.046 {[}+0.024, +0.071{]} on average but not on the median task (\ensuremath{-}0.003).

\subsection{Easy anomalies kept}\label{b4-easy-anomalies-kept}

The tasks of this section pass through every cleaning step except the removal of easy anomalies. One task is left out, because a corrupt value in one test record makes the neighbor-based detectors overflow. Table B7 compares both versions. Easy anomalies favor the detectors. Random forest and XGBOD fall below the ceiling of the 25 detectors, by 0.024 and 0.017.

\begin{table}[tbp]
\centering
\caption{\textbf{Table B7.} The main comparison with the easy anomalies removed and kept (mean \(\mathrm{ap\_norm}\), five labels, 2\% anomaly rate, 10 repetitions; 95\% intervals from resampling the source families). With the larger pool, selection is scored as in Table B1.}
\small\setlength{\tabcolsep}{4pt}%
\setlength{\tabcolsep}{4pt}
\begin{tabularx}{\linewidth}{>{\hsize=1.141\hsize\raggedright\arraybackslash}X >{\hsize=0.930\hsize\raggedleft\arraybackslash}X >{\hsize=0.930\hsize\raggedleft\arraybackslash}X}
\toprule
Mean or difference & Removed (294 tasks) & Kept (293 tasks) \\
\midrule
Default detector D & 0.059 & 0.105 \\
Selection, 25 detectors & 0.068 & 0.124 \\
Ceiling \(O_S\) (25 detectors) & 0.105 & 0.182 \\
Random forest & 0.126 & 0.158 \\
XGBOD & 0.130 & 0.165 \\
TabICL & 0.217 & 0.266 \\
TabPFN & 0.225 & 0.279 \\
Selection, larger pool & 0.093 & 0.148 \\
Ceiling, larger pool & 0.155 & 0.235 \\
TabPFN \ensuremath{-} selection, 25 detectors & +0.157\newline{\scriptsize {[}+0.134, +0.182{]}} & +0.155\newline{\scriptsize {[}+0.134, +0.178{]}} \\
TabPFN \ensuremath{-} ceiling \(O_S\) & +0.120\newline{\scriptsize {[}+0.098, +0.143{]}} & +0.097\newline{\scriptsize {[}+0.076, +0.119{]}} \\
TabPFN \ensuremath{-} XGBOD & +0.096\newline{\scriptsize {[}+0.080, +0.113{]}} & +0.114\newline{\scriptsize {[}+0.099, +0.130{]}} \\
TabPFN \ensuremath{-} selection, larger pool & +0.133\newline{\scriptsize {[}+0.113, +0.155{]}} & +0.132\newline{\scriptsize {[}+0.113, +0.151{]}} \\
TabPFN \ensuremath{-} ceiling, larger pool & +0.070\newline{\scriptsize {[}+0.052, +0.090{]}} & +0.044\newline{\scriptsize {[}+0.026, +0.062{]}} \\
\bottomrule
\end{tabularx}
\end{table}

\subsection{Conditions closer to practice}\label{b5-conditions-closer-to-practice}

This section changes one condition of the main comparison at a time: where the labels come from, how many of them are wrong, whether the normal data are clean, and which tasks are used. Table B8 gives the results by condition and Table B9 those for labels from alerts.

\begin{table*}[t]
\centering
\caption{\textbf{Table B8.} Training against selection and the ceiling by condition, five random labels unless stated (\(\mathrm{ap\_norm}\); 95\% intervals from resampling the source families; 10 repetitions, or 5 for wrong labels). The rows with wrong labels use ten labels, some of which are normal records; compare them with the ten-label row of Table B3. Table 1 gives the values for all tasks without a change. In the contamination rows, the number of tasks is that of the classical methods; TabPFN covers the 282 tasks on which all its repetitions ran. n/a: TabPFN was not run.}
\small\setlength{\tabcolsep}{4pt}%
\footnotesize
\setlength{\tabcolsep}{4pt}
\begin{tabularx}{\textwidth}{>{\hsize=1.341\hsize\raggedright\arraybackslash}X >{\hsize=0.645\hsize\raggedleft\arraybackslash}X >{\hsize=0.972\hsize\raggedleft\arraybackslash}X >{\hsize=0.841\hsize\raggedleft\arraybackslash}X >{\hsize=1.072\hsize\raggedright\arraybackslash}X >{\hsize=1.072\hsize\raggedright\arraybackslash}X >{\hsize=1.072\hsize\raggedright\arraybackslash}X >{\hsize=0.983\hsize\raggedleft\arraybackslash}X}
\toprule
Condition & Tasks & Selection & \(O_S\) & RF \ensuremath{-} \(O_S\) & TabPFN \ensuremath{-} selection & TabPFN \ensuremath{-} \(O_S\) & TabPFN above \(O_S\) \\
\midrule
OddBench tasks & 10 & 0.096 & 0.141 & +0.127\newline{\scriptsize {[}\ensuremath{-}0.005, +0.265{]}} & +0.374\newline{\scriptsize {[}+0.203, +0.552{]}} & +0.329\newline{\scriptsize {[}+0.162, +0.501{]}} & 80\% \\
One-vs-rest tasks (OvrBench) & 284 & 0.067 & 0.104 & +0.017\newline{\scriptsize {[}+0.003, +0.031{]}} & +0.150\newline{\scriptsize {[}+0.127, +0.174{]}} & +0.113\newline{\scriptsize {[}+0.091, +0.135{]}} & 66\% \\
Labels from the top 50 alerts & 294 & 0.063 & 0.105 & +0.075\newline{\scriptsize {[}+0.057, +0.093{]}} & n/a & n/a & n/a \\
Five labels from missed incidents & 294 & 0.061 & 0.105 & +0.011\newline{\scriptsize {[}\ensuremath{-}0.003, +0.026{]}} & +0.158\newline{\scriptsize {[}+0.134, +0.184{]}} & +0.114\newline{\scriptsize {[}+0.092, +0.138{]}} & 65\% \\
1 of 10 labels wrong & 294 & 0.065 & 0.105 & +0.045\newline{\scriptsize {[}+0.029, +0.063{]}} & +0.194\newline{\scriptsize {[}+0.168, +0.223{]}} & +0.154\newline{\scriptsize {[}+0.130, +0.181{]}} & 74\% \\
2 of 10 labels wrong & 294 & 0.064 & 0.105 & +0.034\newline{\scriptsize {[}+0.019, +0.050{]}} & +0.183\newline{\scriptsize {[}+0.158, +0.210{]}} & +0.142\newline{\scriptsize {[}+0.118, +0.167{]}} & 72\% \\
4 of 10 labels wrong & 294 & 0.059 & 0.105 & +0.007\newline{\scriptsize {[}\ensuremath{-}0.006, +0.021{]}} & +0.157\newline{\scriptsize {[}+0.132, +0.182{]}} & +0.111\newline{\scriptsize {[}+0.089, +0.134{]}} & 64\% \\
1\% training contamination & 293 & 0.054 & 0.090 & +0.020\newline{\scriptsize {[}+0.007, +0.033{]}} & n/a & n/a & n/a \\
5\% training contamination & 293 & 0.043 & 0.075 & +0.002\newline{\scriptsize {[}\ensuremath{-}0.009, +0.011{]}} & +0.110\newline{\scriptsize {[}+0.092, +0.129{]}} & +0.079\newline{\scriptsize {[}+0.062, +0.097{]}} & 64\% \\
\bottomrule
\end{tabularx}
\end{table*}

\begin{table*}[t]
\centering
\caption{\textbf{Table B9.} Labels from the default detector's alerts. The first two rows use a labeling pool with half of all test anomalies; in the others 2\% of the pool are anomalies. When a review finds no anomaly, every method uses the default detector. Labels found: median per review. None found: share of the reviews without an anomaly. Mean \(\mathrm{ap\_norm}\), 2\% anomaly rate in the evaluation set, 10 repetitions (5 for the 2\% pool); 95\% intervals from resampling the source families.}
\small\setlength{\tabcolsep}{4pt}%
\footnotesize
\setlength{\tabcolsep}{4pt}
\begin{tabularx}{\textwidth}{>{\hsize=1.108\hsize\raggedright\arraybackslash}X >{\hsize=0.787\hsize\raggedleft\arraybackslash}X >{\hsize=0.663\hsize\raggedleft\arraybackslash}X >{\hsize=1.053\hsize\raggedleft\arraybackslash}X >{\hsize=0.893\hsize\raggedleft\arraybackslash}X >{\hsize=1.108\hsize\raggedright\arraybackslash}X >{\hsize=1.108\hsize\raggedright\arraybackslash}X >{\hsize=1.279\hsize\raggedright\arraybackslash}X}
\toprule
Labels & Labels found & None found & Selection & TabPFN & TabPFN \ensuremath{-} selection & TabPFN \ensuremath{-} \(O_S\) & TabPFN \ensuremath{-} ceiling, larger pool \\
\midrule
Five random labels & 5 & 0\% & 0.068 & 0.225 & +0.157\newline{\scriptsize {[}+0.134, +0.182{]}} & +0.120\newline{\scriptsize {[}+0.098, +0.143{]}} & +0.070\newline{\scriptsize {[}+0.052, +0.090{]}} \\
Top 20 alerts & 9 & 2\% & 0.062 & 0.206 & +0.143\newline{\scriptsize {[}+0.122, +0.166{]}} & +0.101\newline{\scriptsize {[}+0.080, +0.122{]}} & +0.051\newline{\scriptsize {[}+0.034, +0.068{]}} \\
Top 20 alerts, 2\% pool & 1 & 50\% & 0.064 & 0.142 & +0.078\newline{\scriptsize {[}+0.061, +0.096{]}} & +0.036\newline{\scriptsize {[}+0.020, +0.054{]}} & \ensuremath{-}0.013\newline{\scriptsize {[}\ensuremath{-}0.026, +0.001{]}} \\
Top 50 alerts, 2\% pool & 1 & 23\% & 0.066 & 0.175 & +0.109\newline{\scriptsize {[}+0.089, +0.131{]}} & +0.069\newline{\scriptsize {[}+0.050, +0.090{]}} & +0.020\newline{\scriptsize {[}+0.004, +0.036{]}} \\
Top 100 alerts, 2\% pool & 3 & 7\% & 0.068 & 0.202 & +0.134\newline{\scriptsize {[}+0.112, +0.158{]}} & +0.097\newline{\scriptsize {[}+0.075, +0.119{]}} & +0.047\newline{\scriptsize {[}+0.030, +0.065{]}} \\
\bottomrule
\end{tabularx}
\end{table*}

\textbf{Labels from alerts.} With 50 reviewed alerts from the 2\% pool, TabPFN is more than 0.02 above the ceiling of the larger pool on 83 tasks and more than 0.02 below it on 151. With 100 reviewed alerts the counts are 111 and 125. The learners react differently: XGBOD falls from 0.130 with random labels to 0.079 with the top 20 alerts and 0.103 with the top 50, while random forest rises from 0.126 to 0.133 and 0.180.

\textbf{The 10 OddBench tasks.} In these tasks one value of the label is the anomaly, instead of all smaller classes, and the lead of TabPFN is larger than on average: TabPFN scores 0.470, selection 0.096 and the ceiling 0.141. In two of them other columns can reveal the label: Kickstarter Campaigns labels a campaign as failed or successful and keeps the pledged sum and the goal, and Political Interest Misinformation keeps an identifier and the answering times of the respondent. Without these two the scores are 0.337, 0.063 and 0.103.

\textbf{Columns that give the label away} (exploratory). The cleaning tool also searches the source tables for two signs of a leak, from the table and its labels only. In the first, at least 98\% of the rows that share a value of a column also share the label, so the value names a subject. In the second, the difference or ratio of two columns separates the classes with a ROC-AUC of at least 0.99. It finds them on 14 of the 294 tasks. In Financial Market Signals, for example, the label follows from two moving averages. On the 280 other tasks selection reaches 0.065, the ceiling 0.102, XGBOD 0.124 and TabPFN 0.212, and the order of the three options is the same.

\textbf{Tasks by data source} (exploratory). On the 211 tasks from code repositories that copy no public suite, TabPFN exceeds the ceiling by 0.136 ({[}+0.110, +0.163{]}). On the 73 tasks from public classification suites, where overlap with the development of the pretrained models is most likely, the lead is 0.084 ({[}+0.050, +0.124{]}). The remaining ten tasks come from repositories but share a family with a public suite, and are in neither group.

\textbf{Control: normal records labeled as anomalies.} Trained on five normal records labeled as anomalies, TabPFN reaches 0.051, below the default detector (0.058). The control ran on 250 of the 294 tasks; with real labels TabPFN scores 0.225 on them, the same as on all. A random ranking scores 0.011. The score above this level comes mostly from tasks that are easy for detectors as well: over the tasks, the score of TabPFN in this control follows that of the default detector (rank correlation 0.74), and the 25 tasks with the highest values supply 60\% of its total. With uninformative labels the classifier thus acts as a weak detector.

\textbf{Several known and several new classes} (Table B10). One class is the normal data. The labels come from half of the other classes, rounded down, and the methods are scored on either half.

\begin{table*}[t]
\centering
\caption{\textbf{Table B10.} Labels from half of the anomaly classes, 45 tasks in 13 source families, 2\% rate (Section 4.4). Random: five labels; alerts: the anomalies among the default's top 20 alerts. The 13 families are 20 Newsgroups, CIFAR-10, covertype, digits, Fashion-MNIST, gas-drift, HAR, letter, page-blocks, satimage, volkert, waveform and wine.}
\small\setlength{\tabcolsep}{4pt}%
\scriptsize
\setlength{\tabcolsep}{3pt}
\begin{tabularx}{\textwidth}{>{\hsize=1.343\hsize\raggedright\arraybackslash}X >{\hsize=0.670\hsize\raggedleft\arraybackslash}X >{\hsize=1.063\hsize\raggedleft\arraybackslash}X >{\hsize=0.920\hsize\raggedleft\arraybackslash}X >{\hsize=0.670\hsize\raggedleft\arraybackslash}X >{\hsize=0.670\hsize\raggedleft\arraybackslash}X >{\hsize=0.902\hsize\raggedleft\arraybackslash}X >{\hsize=1.381\hsize\raggedright\arraybackslash}X >{\hsize=1.381\hsize\raggedright\arraybackslash}X}
\toprule
Labels, scored on & D & Selection & \(O_S\) & LR & RF & TabPFN & TabPFN \ensuremath{-} selection & TabPFN \ensuremath{-} \(O_S\) \\
\midrule
Random, seen classes & 0.306 & 0.333 & 0.389 & 0.434 & 0.429 & 0.558 & +0.225\newline{\scriptsize {[}+0.153, +0.295{]}} & +0.169\newline{\scriptsize {[}+0.096, +0.237{]}} \\
Random, unseen classes & 0.293 & 0.310 & 0.376 & 0.259 & 0.271 & 0.444 & +0.134\newline{\scriptsize {[}+0.084, +0.183{]}} & +0.068\newline{\scriptsize {[}+0.005, +0.118{]}} \\
Alerts, seen classes & 0.310 & 0.327 & 0.391 & 0.397 & 0.384 & 0.514 & +0.188\newline{\scriptsize {[}+0.118, +0.262{]}} & +0.123\newline{\scriptsize {[}+0.056, +0.186{]}} \\
Alerts, unseen classes & 0.290 & 0.301 & 0.373 & 0.271 & 0.284 & 0.435 & +0.134\newline{\scriptsize {[}+0.070, +0.207{]}} & +0.062\newline{\scriptsize {[}+0.002, +0.114{]}} \\
\bottomrule
\end{tabularx}
\end{table*}

\subsection{Full normals, tuned detectors and changed tables}\label{b6-full-normals-tuned-detectors-and-changed-tables}

\textbf{Tuning.} Each semi-supervised detector gets one setting, the best of those tried on 131 development tasks, and keeps it on every held-out task. For the five deep detectors we tried the library default and 15 random draws of learning rate, number of epochs, hidden layers, representation size and batch size; for XGBOD, three ways to form the normal sample and eight tree settings. For DevNet and RoSAS the library default was best. The classifiers, with and without pretraining, are not tuned.

\textbf{Changed tables} (Table B12). All detectors and learners are refitted on the changed tables. Reordering, sign-flipping and nonlinearly rescaling the columns changes TabPFN by less than 0.001 and TabICL by 0.003. On tables cut to a random half of their columns, TabPFN still exceeds XGBOD by 0.066 and the ceiling by 0.057. This is the stronger test, because TabPFN itself averages over reordered versions of a table \cite{ref77}.

\begin{table}[tbp]
\centering
\caption{\textbf{Table B11.} TabPFN against XGBOD with the full normal sample and against the tuned semi-supervised detectors, 294 tasks (settings chosen on the development tasks and then fixed). Cross-fitted: each normal record is scored by detectors trained without it (five folds). In-sample: it is scored by detectors trained with it.}
\small\setlength{\tabcolsep}{4pt}%
\setlength{\tabcolsep}{4pt}
\begin{tabularx}{\linewidth}{>{\hsize=1.447\hsize\raggedright\arraybackslash}X >{\hsize=0.527\hsize\raggedleft\arraybackslash}X >{\hsize=1.027\hsize\raggedleft\arraybackslash}X}
\toprule
Method & Mean & TabPFN \ensuremath{-} method \\
\midrule
XGBOD, full normals, cross-fitted scores & 0.132 & +0.094\newline{\scriptsize {[}+0.078, +0.111{]}} \\
XGBOD, full normals, in-sample scores & 0.132 & +0.093\newline{\scriptsize {[}+0.078, +0.110{]}} \\
DevNet, tuned & 0.101 & +0.124\newline{\scriptsize {[}+0.102, +0.148{]}} \\
PReNet, tuned & 0.102 & +0.123\newline{\scriptsize {[}+0.103, +0.144{]}} \\
Deep SAD, tuned & 0.111 & +0.114\newline{\scriptsize {[}+0.096, +0.134{]}} \\
FEAWAD, tuned & 0.070 & +0.155\newline{\scriptsize {[}+0.129, +0.182{]}} \\
RoSAS, tuned & 0.112 & +0.113\newline{\scriptsize {[}+0.094, +0.134{]}} \\
XGBOD, tuned & 0.133 & +0.092\newline{\scriptsize {[}+0.076, +0.109{]}} \\
\bottomrule
\end{tabularx}
\end{table}

\begin{table*}[t]
\centering
\caption{\textbf{Table B12.} The pretrained classifiers on changed tables. Disguised: columns reordered, sign-flipped and passed through random arcsinh scalings. Half tables: a random half of the columns, disguised in the same way. The last column uses five repetitions; for TabPFN it covers 58 of the 59 tasks.}
\small\setlength{\tabcolsep}{4pt}%
\setlength{\tabcolsep}{4pt}
\begin{tabularx}{\textwidth}{>{\hsize=1.249\hsize\raggedright\arraybackslash}X >{\hsize=0.979\hsize\raggedleft\arraybackslash}X >{\hsize=0.886\hsize\raggedleft\arraybackslash}X >{\hsize=0.886\hsize\raggedleft\arraybackslash}X}
\toprule
Difference & Disguised tables, 294 tasks & Half tables, 294 tasks & Half tables, new type \\
\midrule
TabPFN, change from the unchanged tables & 0.000\newline{\scriptsize {[}\ensuremath{-}0.002, +0.003{]}} & \ensuremath{-}0.071\newline{\scriptsize {[}\ensuremath{-}0.089, \ensuremath{-}0.054{]}} & \ensuremath{-}0.033\newline{\scriptsize {[}\ensuremath{-}0.066, \ensuremath{-}0.001{]}} \\
TabPFN \ensuremath{-} selection & +0.155\newline{\scriptsize {[}+0.132, +0.180{]}} & +0.102\newline{\scriptsize {[}+0.085, +0.122{]}} & +0.050\newline{\scriptsize {[}+0.012, +0.104{]}} \\
TabPFN \ensuremath{-} \(O_S\) & +0.111\newline{\scriptsize {[}+0.089, +0.133{]}} & +0.057\newline{\scriptsize {[}+0.040, +0.076{]}} & \ensuremath{-}0.054\newline{\scriptsize {[}\ensuremath{-}0.098, +0.003{]}} \\
TabPFN \ensuremath{-} XGBOD & +0.095\newline{\scriptsize {[}+0.079, +0.112{]}} & +0.066\newline{\scriptsize {[}+0.053, +0.081{]}} & +0.078\newline{\scriptsize {[}+0.039, +0.123{]}} \\
TabICL, change from the unchanged tables & \ensuremath{-}0.003\newline{\scriptsize {[}\ensuremath{-}0.005, \ensuremath{-}0.001{]}} & \ensuremath{-}0.069\newline{\scriptsize {[}\ensuremath{-}0.087, \ensuremath{-}0.053{]}} & \ensuremath{-}0.036\newline{\scriptsize {[}\ensuremath{-}0.073, \ensuremath{-}0.003{]}} \\
TabICL \ensuremath{-} selection & +0.144\newline{\scriptsize {[}+0.122, +0.167{]}} & +0.096\newline{\scriptsize {[}+0.079, +0.115{]}} & +0.044\newline{\scriptsize {[}+0.002, +0.101{]}} \\
TabICL \ensuremath{-} \(O_S\) & +0.099\newline{\scriptsize {[}+0.079, +0.121{]}} & +0.051\newline{\scriptsize {[}+0.035, +0.069{]}} & \ensuremath{-}0.059\newline{\scriptsize {[}\ensuremath{-}0.111, +0.004{]}} \\
TabICL \ensuremath{-} XGBOD & +0.084\newline{\scriptsize {[}+0.069, +0.099{]}} & +0.060\newline{\scriptsize {[}+0.047, +0.074{]}} & +0.072\newline{\scriptsize {[}+0.032, +0.124{]}} \\
\bottomrule
\end{tabularx}
\end{table*}

\subsection{One labeled and one new type, and the rules set in advance}\label{b7-one-labeled-and-one-new-type-and-the-rules-set-in-advance}

\textbf{Sources.} The 19 families are 20 Newsgroups, cardiotocography, CIFAR-10, covertype, digits, Fashion-MNIST, gas-drift, HAR, isolet, letter, page-blocks, satimage, segment, steel-plates, texture, volkert, waveform, wine and yeast. The source digits is counted as tabular; its 64 columns summarize small images. As a control, one class was split into two random halves that play the two types: known and new scores then differ by less than 0.005 for every method of the control, which did not include CatBoost.

\begin{table*}[t]
\centering
\caption{\textbf{Table B13.} One labeled and one new anomaly type, 59 cleaned tasks in 19 source families: mean \(\mathrm{ap\_norm}\) on the labeled type (known), on the other type (new) and on both together (mixed), with five labels, 2\% anomaly rate and 10 repetitions, and paired differences with 95\% intervals from resampling the source families. The two types swap roles, so the default detector and the ceiling, whose scores do not depend on the labels, have the same mean on both. CatBoost is exploratory. LimiX and FlexTab have 5 repetitions and are compared on these. An empty cell marks a value that is not shown.}
\small\setlength{\tabcolsep}{4pt}%
\footnotesize
\setlength{\tabcolsep}{4pt}
\begin{tabularx}{\textwidth}{>{\hsize=1.614\hsize\raggedright\arraybackslash}X >{\hsize=0.709\hsize\raggedleft\arraybackslash}X >{\hsize=0.673\hsize\raggedleft\arraybackslash}X >{\hsize=0.709\hsize\raggedleft\arraybackslash}X >{\hsize=1.106\hsize\raggedright\arraybackslash}X >{\hsize=1.083\hsize\raggedright\arraybackslash}X >{\hsize=1.106\hsize\raggedright\arraybackslash}X}
\toprule
Method & Known type & New type & Mixed & \ensuremath{-} \(O_S\), known & \ensuremath{-} D, new & \ensuremath{-} \(O_S\), mixed \\
\midrule
\emph{No training on the labels} & & & & & & \\
Default detector D & 0.175 & 0.175 & 0.166 & & & \\
Label-based selection & 0.195 & 0.166 & 0.171 & & \ensuremath{-}0.009\newline{\scriptsize {[}\ensuremath{-}0.023, +0.004{]}} & \\
ZEN, pretrained & 0.169 & 0.169 & 0.153 & \ensuremath{-}0.077\newline{\scriptsize {[}\ensuremath{-}0.114, \ensuremath{-}0.041{]}} & \ensuremath{-}0.006\newline{\scriptsize {[}\ensuremath{-}0.034, +0.026{]}} & \ensuremath{-}0.077\newline{\scriptsize {[}\ensuremath{-}0.116, \ensuremath{-}0.039{]}} \\
Ceiling \(O_S\) & 0.246 & 0.246 & 0.231 & & & \\
\emph{Semi-supervised detectors without pretraining} & & & & & & \\
DevNet & 0.435 & 0.064 & 0.236 & +0.189\newline{\scriptsize {[}+0.125, +0.244{]}} & \ensuremath{-}0.111\newline{\scriptsize {[}\ensuremath{-}0.191, \ensuremath{-}0.037{]}} & +0.005\newline{\scriptsize {[}\ensuremath{-}0.024, +0.038{]}} \\
PReNet & 0.466 & 0.071 & 0.260 & +0.220\newline{\scriptsize {[}+0.139, +0.290{]}} & \ensuremath{-}0.104\newline{\scriptsize {[}\ensuremath{-}0.178, \ensuremath{-}0.036{]}} & +0.030\newline{\scriptsize {[}0.000, +0.066{]}} \\
Deep SAD & 0.439 & 0.117 & 0.274 & +0.193\newline{\scriptsize {[}+0.118, +0.260{]}} & \ensuremath{-}0.058\newline{\scriptsize {[}\ensuremath{-}0.116, \ensuremath{-}0.005{]}} & +0.043\newline{\scriptsize {[}+0.016, +0.072{]}} \\
FEAWAD & 0.268 & 0.039 & 0.137 & +0.021\newline{\scriptsize {[}\ensuremath{-}0.023, +0.062{]}} & \ensuremath{-}0.136\newline{\scriptsize {[}\ensuremath{-}0.225, \ensuremath{-}0.054{]}} & \ensuremath{-}0.093\newline{\scriptsize {[}\ensuremath{-}0.149, \ensuremath{-}0.035{]}} \\
RoSAS & 0.488 & 0.088 & 0.278 & +0.241\newline{\scriptsize {[}+0.154, +0.314{]}} & \ensuremath{-}0.087\newline{\scriptsize {[}\ensuremath{-}0.158, \ensuremath{-}0.024{]}} & +0.047\newline{\scriptsize {[}+0.018, +0.082{]}} \\
XGBOD & 0.436 & 0.114 & 0.261 & +0.190\newline{\scriptsize {[}+0.127, +0.242{]}} & \ensuremath{-}0.061\newline{\scriptsize {[}\ensuremath{-}0.102, \ensuremath{-}0.022{]}} & +0.031\newline{\scriptsize {[}+0.001, +0.060{]}} \\
\emph{Classifiers without pretraining} & & & & & & \\
Logistic regression & 0.465 & 0.074 & 0.254 & +0.218\newline{\scriptsize {[}+0.147, +0.281{]}} & \ensuremath{-}0.101\newline{\scriptsize {[}\ensuremath{-}0.188, \ensuremath{-}0.026{]}} & +0.023\newline{\scriptsize {[}\ensuremath{-}0.013, +0.067{]}} \\
Random forest & 0.462 & 0.056 & 0.244 & +0.215\newline{\scriptsize {[}+0.153, +0.268{]}} & \ensuremath{-}0.119\newline{\scriptsize {[}\ensuremath{-}0.205, \ensuremath{-}0.042{]}} & +0.014\newline{\scriptsize {[}\ensuremath{-}0.024, +0.054{]}} \\
XGBoost & 0.413 & 0.057 & 0.221 & +0.167\newline{\scriptsize {[}+0.118, +0.212{]}} & \ensuremath{-}0.118\newline{\scriptsize {[}\ensuremath{-}0.207, \ensuremath{-}0.038{]}} & \ensuremath{-}0.010\newline{\scriptsize {[}\ensuremath{-}0.055, +0.037{]}} \\
CatBoost & 0.504 & 0.067 & 0.274 & +0.258\newline{\scriptsize {[}+0.188, +0.318{]}} & \ensuremath{-}0.108\newline{\scriptsize {[}\ensuremath{-}0.189, \ensuremath{-}0.034{]}} & +0.043\newline{\scriptsize {[}+0.006, +0.084{]}} \\
\emph{Pretrained classifiers} & & & & & & \\
TabICL & 0.587 & 0.201 & 0.388 & +0.340\newline{\scriptsize {[}+0.250, +0.418{]}} & +0.025\newline{\scriptsize {[}\ensuremath{-}0.012, +0.078{]}} & +0.157\newline{\scriptsize {[}+0.104, +0.213{]}} \\
TabPFN & 0.587 & 0.207 & 0.391 & +0.341\newline{\scriptsize {[}+0.249, +0.421{]}} & +0.032\newline{\scriptsize {[}\ensuremath{-}0.004, +0.083{]}} & +0.161\newline{\scriptsize {[}+0.105, +0.217{]}} \\
LimiX & 0.620 & 0.195 & 0.403 & +0.374\newline{\scriptsize {[}+0.277, +0.466{]}} & +0.022\newline{\scriptsize {[}\ensuremath{-}0.025, +0.088{]}} & +0.173\newline{\scriptsize {[}+0.118, +0.238{]}} \\
FlexTab, classifier & 0.559 & 0.156 & 0.351 & +0.313\newline{\scriptsize {[}+0.226, +0.390{]}} & \ensuremath{-}0.017\newline{\scriptsize {[}\ensuremath{-}0.084, +0.059{]}} & +0.121\newline{\scriptsize {[}+0.079, +0.180{]}} \\
\emph{Pretrained semi-supervised detector} & & & & & & \\
FlexTab, anomaly model & 0.551 & 0.187 & 0.363 & +0.305\newline{\scriptsize {[}+0.216, +0.383{]}} & +0.013\newline{\scriptsize {[}\ensuremath{-}0.026, +0.072{]}} & +0.133\newline{\scriptsize {[}+0.082, +0.192{]}} \\
\bottomrule
\end{tabularx}
\end{table*}

\textbf{The larger pool.} Table B14 gives the results with the larger pool. The stronger default of Section 4.4 is the one candidate of the larger pool that works best on new types in all other source families; it is LOF with 3 neighbors every time, which is also one of the 25 detectors.

\textbf{Further results.} TabPFN exceeds CatBoost by +0.083 {[}+0.049, +0.122{]} on the known type, +0.140 {[}+0.052, +0.230{]} on the new type and +0.117 {[}+0.056, +0.178{]} on the mix. Selection gains nothing on the new type: it is level with the default detector there (\ensuremath{-}0.009 {[}\ensuremath{-}0.023, +0.004{]}), since the labels show only the known type. Three sources of this test (page-blocks, satimage and volkert) also occur in the development data that chose the default detector. Without them (51 tasks, 16 families) the result on the new type stands: TabPFN is level with the default detector (+0.035 {[}\ensuremath{-}0.006, +0.095{]}), and every learner without pretraining falls below it. Without the three image and text sources the picture is the same: on the remaining 50 tasks TabPFN is level with the default detector on the new type (+0.035 {[}\ensuremath{-}0.007, +0.096{]}) and passes the ceiling on the mix by 0.172 ({[}+0.111, +0.235{]}).

\textbf{LimiX on the new type.} LimiX misses rule 38 of Table B15 narrowly: the interval of its difference from the default detector reaches \ensuremath{-}0.025, below the margin of \ensuremath{-}0.02. It falls behind TabPFN mainly on the nine tasks of the family digits, where the default detector is strong (0.434): there LimiX is 0.082 below it, and TabPFN is 0.002 above it in the same repetitions. Without this family the difference of LimiX is +0.041 {[}\ensuremath{-}0.005, +0.104{]} (exploratory).

\textbf{Control on the new type} (exploratory). TabPFN was also trained on five normal records labeled as anomalies, on all 59 tasks with five repetitions. On the new type it then scores 0.094, against 0.206 with real labels of the other type in the same repetitions, a difference of +0.112 {[}+0.034, +0.192{]} (median 0.026). Without real labels it is 0.080 below the default detector ({[}\ensuremath{-}0.150, \ensuremath{-}0.021{]}). TabPFN thus keeps up with the detector on a new type because of what it learns from the known one. The gain is largest on gas-drift, texture, digits and waveform. Without digits and gas-drift, which supply two thirds of the total gain, it remains, at +0.048 {[}+0.016, +0.089{]} (47 tasks, median 0.014).

\textbf{ZEN on the new type.} TabPFN is above ZEN by 0.038 on average, and the interval just includes zero (rule 48). The difference varies strongly between families: it is largest on gas-drift (+0.34), and ZEN is ahead on cardiotocography, HAR and satimage. With 19 families, a true difference of about 0.06 would be needed to detect it reliably.

\begin{table*}[t]
\centering
\caption{\textbf{Table B14.} The larger pool on the tasks of Sections 4.4 and 4.5: mean \(\mathrm{ap\_norm}\), five labels, 2\% anomaly rate, 10 repetitions, and paired differences with 95\% intervals (19 source families; 58 repositories). Selection is scored as in Table B1, so its scores differ slightly from Tables B13 and B16. An empty cell marks a value that is not shown.}
\small\setlength{\tabcolsep}{4pt}%
\small
\setlength{\tabcolsep}{4pt}
\begin{tabularx}{\textwidth}{>{\hsize=1.225\hsize\raggedright\arraybackslash}X >{\hsize=0.944\hsize\raggedright\arraybackslash}X >{\hsize=0.944\hsize\raggedright\arraybackslash}X >{\hsize=0.944\hsize\raggedright\arraybackslash}X >{\hsize=0.944\hsize\raggedright\arraybackslash}X}
\toprule
& Known type & New type & Mixed & 58 separate datasets \\
\midrule
Selection, 25 detectors & 0.194 & 0.164 & 0.168 & 0.092 \\
Selection, larger pool & 0.235 & 0.182 & 0.197 & 0.139 \\
Ceiling, 25 detectors & 0.246 & 0.246 & 0.231 & 0.140 \\
Ceiling, larger pool & 0.325 & 0.325 & 0.300 & 0.210 \\
Stronger default (LOF, 3 neighbors) & 0.197 & 0.197 & 0.187 & \\
TabPFN \ensuremath{-} selection, larger pool & +0.352\newline{\scriptsize {[}+0.268, +0.427{]}} & +0.025\newline{\scriptsize {[}\ensuremath{-}0.016, +0.082{]}} & +0.194\newline{\scriptsize {[}+0.141, +0.249{]}} & +0.166\newline{\scriptsize {[}+0.113, +0.224{]}} \\
TabPFN \ensuremath{-} ceiling, larger pool & +0.263\newline{\scriptsize {[}+0.184, +0.341{]}} & \ensuremath{-}0.117\newline{\scriptsize {[}\ensuremath{-}0.169, \ensuremath{-}0.054{]}} & +0.091\newline{\scriptsize {[}+0.044, +0.148{]}} & +0.095\newline{\scriptsize {[}+0.047, +0.150{]}} \\
TabPFN \ensuremath{-} stronger default & +0.390\newline{\scriptsize {[}+0.297, +0.470{]}} & +0.010\newline{\scriptsize {[}\ensuremath{-}0.033, +0.065{]}} & +0.204\newline{\scriptsize {[}+0.146, +0.261{]}} & \\
TabICL \ensuremath{-} selection, larger pool & +0.351\newline{\scriptsize {[}+0.270, +0.424{]}} & +0.019\newline{\scriptsize {[}\ensuremath{-}0.025, +0.076{]}} & +0.191\newline{\scriptsize {[}+0.141, +0.244{]}} & +0.152\newline{\scriptsize {[}+0.102, +0.208{]}} \\
TabICL \ensuremath{-} ceiling, larger pool & +0.262\newline{\scriptsize {[}+0.186, +0.337{]}} & \ensuremath{-}0.124\newline{\scriptsize {[}\ensuremath{-}0.179, \ensuremath{-}0.058{]}} & +0.088\newline{\scriptsize {[}+0.044, +0.145{]}} & +0.080\newline{\scriptsize {[}+0.035, +0.134{]}} \\
TabICL \ensuremath{-} stronger default & +0.389\newline{\scriptsize {[}+0.298, +0.467{]}} & +0.003\newline{\scriptsize {[}\ensuremath{-}0.042, +0.059{]}} & +0.201\newline{\scriptsize {[}+0.145, +0.257{]}} & \\
\bottomrule
\end{tabularx}
\end{table*}

\textbf{Combining the classifier with the detector.} The \emph{combined score} of a record is \(\log(p/(1-p)) + e/2\). Here \(p\) is the anomaly probability of TabPFN and \(e\) the evidence of the default detector: the negative base-10 logarithm of the share of validation normals that this detector scores at least as high as the record. It helps slightly on a new type (+0.012 {[}+0.003, +0.022{]}) and costs about as much on the known type (\ensuremath{-}0.009 {[}\ensuremath{-}0.014, \ensuremath{-}0.006{]}). On the 294 main tasks it lowers the score by 0.009. There the detector supports TabPFN's false alarms more than the anomalies: compared with the average normal record, \(e\) is higher by 0.48 for the 2\% of normal records that TabPFN ranks highest, and by 0.21 for the anomalies (exploratory).

\textbf{Giving TabPFN the detector scores.} With the 25 detector scores of every record as extra columns, TabPFN scores 0.066 lower on average over 293 main tasks (one task holds a value too large to refit the detectors, 5 repetitions), 0.110 lower on the 58 separate datasets, and also lower on new types (rules 25 to 27). The scores of the normal records come from detectors trained without them. In an exploratory test on 40 tasks, adding 25 columns of random numbers already caused a third of the loss seen there.

\textbf{The success criteria.} We wrote 49 criteria, called \emph{rules} here, before computing the scores they concern (Table B15). The rules for the lead of TabPFN over selection, the ceiling and XGBOD hold on the main tasks and on the 58 separate datasets. Rules 12, 13, 20, 25, 26, 27, 29, 35, 36, 38, 43 and 48 are not fully met; they concern new anomaly types, the combination of TabPFN with detectors, whether FlexTab scores higher than TabPFN, and one label for training against all labels for choosing in the larger pool. Seven secondary rules follow below.

\begin{table*}[t]
\centering
\caption{\textbf{Table B15.} The rules set in advance and their outcomes, rules 1 to 20 on the main and two-type tasks, 21 to 24 on the separate test, 25 to 27 on detector scores as extra columns, 28 to 32 with the larger pool, 33 to 37 on the anomaly model of FlexTab, 38 to 40 on LimiX with one known and one new type, 41 to 44 on one or two labels for training against all labels for choosing, 45 to 49 on ZEN. \(k\) is the number of labels. The hedge of a learner is the average of its scores and the default detector's, both mapped to percentiles of the validation normals. Where a rule covers several comparisons, ``lowest interval'' gives the one with the lowest lower bound.}
\small\setlength{\tabcolsep}{4pt}%
\htxdensetablefont
\setlength{\tabcolsep}{4pt}
\scriptsize\setlength{\tabcolsep}{3pt}
\begin{tabularx}{\textwidth}{>{\hsize=0.505\hsize\raggedright\arraybackslash}X >{\hsize=1.705\hsize\raggedright\arraybackslash}X >{\hsize=1.273\hsize\raggedright\arraybackslash}X >{\hsize=0.518\hsize\raggedright\arraybackslash}X}
\toprule
Rule & Criterion & Estimate on the cleaned tasks & Outcome \\
\midrule
1 & TabPFN \ensuremath{-} selection, interval above 0 & +0.157\newline{\scriptsize {[}+0.134, +0.182{]}} & holds \\
2 & TabPFN \ensuremath{-} \(O_S\), interval above 0 & +0.120\newline{\scriptsize {[}+0.098, +0.143{]}} & holds \\
3 & TabPFN \ensuremath{-} XGBOD, interval above 0 & +0.096\newline{\scriptsize {[}+0.080, +0.113{]}} & holds \\
4 & Rules 1 to 3 with the easy anomalies kept & +0.155\newline{\scriptsize {[}+0.134, +0.178{]}}; +0.097\newline{\scriptsize {[}+0.076, +0.119{]}}; +0.114\newline{\scriptsize {[}+0.099, +0.130{]}} & holds \\
5 & TabPFN \ensuremath{-} RF, XGBOD and Deep SAD, interval above 0 (known, new, mixed) & lowest interval: +0.126\newline{\scriptsize {[}+0.085, +0.168{]}}; +0.090\newline{\scriptsize {[}+0.030, +0.152{]}}; +0.117\newline{\scriptsize {[}+0.081, +0.153{]}} & holds \\
6 & TabPFN \ensuremath{-} ceiling, larger pool, interval above 0 & +0.070\newline{\scriptsize {[}+0.052, +0.090{]}} & holds \\
7 & TabPFN \ensuremath{-} selection, larger pool, interval above 0 & +0.133\newline{\scriptsize {[}+0.113, +0.155{]}} & holds \\
8 & Rule 7 with the easy anomalies kept & +0.132\newline{\scriptsize {[}+0.113, +0.151{]}} & holds \\
9 & Rule 6 with the easy anomalies kept & +0.044\newline{\scriptsize {[}+0.026, +0.062{]}} & holds \\
10 & LR \ensuremath{-} selection at least 0.02, interval above 0 (\(k=3\); \(k=5\); 30 repetitions) & +0.023\newline{\scriptsize {[}+0.011, +0.035{]}}; +0.031\newline{\scriptsize {[}+0.018, +0.045{]}} & holds \\
11 & hedged LR \ensuremath{-} default detector, both trained on contaminated normals, at least 0.02 (5\% contamination) & +0.026\newline{\scriptsize {[}+0.021, +0.032{]}} & holds \\
12 & TabPFN \ensuremath{-} selection; TabPFN \ensuremath{-} D, new type; interval above 0 & +0.041\newline{\scriptsize {[}\ensuremath{-}0.002, +0.096{]}}; +0.032\newline{\scriptsize {[}\ensuremath{-}0.004, +0.083{]}} & not met; not met \\
13 & TabICL \ensuremath{-} selection; TabICL \ensuremath{-} D, new type; interval above 0 & +0.035\newline{\scriptsize {[}\ensuremath{-}0.010, +0.091{]}}; +0.025\newline{\scriptsize {[}\ensuremath{-}0.012, +0.078{]}} & not met; not met \\
14 & TabPFN \ensuremath{-} each semi-supervised detector, interval above 0 (known, new, mixed) & lowest interval: +0.100\newline{\scriptsize {[}+0.069, +0.135{]}}; +0.090\newline{\scriptsize {[}+0.030, +0.152{]}}; +0.114\newline{\scriptsize {[}+0.068, +0.155{]}} & holds \\
15 & XGBoost \ensuremath{-} D, new type, interval below 0; TabPFN \ensuremath{-} XGBoost, interval above 0 (known, new, mixed) & \ensuremath{-}0.118\newline{\scriptsize {[}\ensuremath{-}0.207, \ensuremath{-}0.038{]}}; +0.174\newline{\scriptsize {[}+0.117, +0.229{]}}; +0.150\newline{\scriptsize {[}+0.055, +0.247{]}}; +0.170\newline{\scriptsize {[}+0.092, +0.245{]}} & holds; holds \\
16 & TabPFN \ensuremath{-} XGBOD with full normals, interval above 0 (main; two-type) & lowest interval: +0.093\newline{\scriptsize {[}+0.078, +0.110{]}}; +0.075\newline{\scriptsize {[}+0.028, +0.121{]}} & holds \\
17 & TabPFN \ensuremath{-} each tuned semi-supervised detector, interval above 0 (main; two-type) & lowest interval: +0.092\newline{\scriptsize {[}+0.076, +0.109{]}}; +0.103\newline{\scriptsize {[}+0.038, +0.166{]}} & holds \\
18 & TabPFN and TabICL on half tables: above selection, \(O_S\) and XGBOD; disguised: change above \ensuremath{-}0.02; half tables, new type: above RF, XGBOD and Deep SAD & lowest interval: +0.051\newline{\scriptsize {[}+0.035, +0.069{]}}; \ensuremath{-}0.003\newline{\scriptsize {[}\ensuremath{-}0.005, \ensuremath{-}0.001{]}}; +0.070\newline{\scriptsize {[}+0.026, +0.118{]}} & holds; holds; holds \\
19 & combined score: new type above TabPFN; known type loses less than 0.01 (bound above \ensuremath{-}0.02); new type above D & +0.012\newline{\scriptsize {[}+0.003, +0.022{]}}; \ensuremath{-}0.009\newline{\scriptsize {[}\ensuremath{-}0.014, \ensuremath{-}0.006{]}}; +0.044\newline{\scriptsize {[}+0.007, +0.091{]}} & holds; holds; holds \\
20 & combined score, main tasks: above TabPFN; bound above \ensuremath{-}0.01; fewer tasks on which the best detector (chosen on the other repetitions) leads by more than 0.02 & \ensuremath{-}0.009\newline{\scriptsize {[}\ensuremath{-}0.011, \ensuremath{-}0.007{]}}; 12 tasks for TabPFN alone, 7 for the combined score & not met; not met; holds \\
\bottomrule
\end{tabularx}
\end{table*}

\begin{table*}[t]
\centering
\caption{\textbf{Table B15} (continued)}
\small\setlength{\tabcolsep}{4pt}%
\htxdensetablefont
\setlength{\tabcolsep}{4pt}
\scriptsize\setlength{\tabcolsep}{3pt}
\begin{tabularx}{\textwidth}{>{\hsize=0.505\hsize\raggedright\arraybackslash}X >{\hsize=1.705\hsize\raggedright\arraybackslash}X >{\hsize=1.273\hsize\raggedright\arraybackslash}X >{\hsize=0.518\hsize\raggedright\arraybackslash}X}
\toprule
Rule & Criterion & Estimate on the cleaned tasks & Outcome \\
\midrule
21 & TabPFN \ensuremath{-} selection, separate test of 58 datasets, interval above 0 & +0.214\newline{\scriptsize {[}+0.150, +0.282{]}} & holds \\
22 & TabPFN \ensuremath{-} \(O_S\), separate test of 58 datasets, interval above 0 & +0.164\newline{\scriptsize {[}+0.105, +0.229{]}} & holds \\
23 & TabPFN \ensuremath{-} XGBOD, separate test of 58 datasets, interval above 0 & +0.131\newline{\scriptsize {[}+0.087, +0.181{]}} & holds \\
24 & TabICL and LimiX \ensuremath{-} selection, separate test of 58 datasets, interval above 0 & +0.200\newline{\scriptsize {[}+0.139, +0.264{]}}; +0.222\newline{\scriptsize {[}+0.155, +0.291{]}} & holds \\
25 & TabPFN with the 25 detector scores as extra columns \ensuremath{-} TabPFN, main tasks, interval above 0 & \ensuremath{-}0.066\newline{\scriptsize {[}\ensuremath{-}0.079, \ensuremath{-}0.053{]}} & not met \\
26 & TabPFN with the 25 detector scores as extra columns \ensuremath{-} TabPFN, new type, interval above 0 & \ensuremath{-}0.044\newline{\scriptsize {[}\ensuremath{-}0.074, \ensuremath{-}0.014{]}} & not met \\
27 & TabPFN with the 25 detector scores as extra columns \ensuremath{-} TabPFN, 58 separate datasets, interval above 0 & \ensuremath{-}0.110\newline{\scriptsize {[}\ensuremath{-}0.152, \ensuremath{-}0.071{]}} & not met \\
28 & TabPFN \ensuremath{-} selection, larger pool, new type, interval above \ensuremath{-}0.02 & +0.025\newline{\scriptsize {[}\ensuremath{-}0.016, +0.082{]}} & holds \\
29 & TabPFN \ensuremath{-} stronger default from the larger pool, new type, interval above \ensuremath{-}0.02 & +0.010\newline{\scriptsize {[}\ensuremath{-}0.033, +0.065{]}} & not met \\
30 & TabPFN \ensuremath{-} selection, larger pool, mixed, interval above 0 & +0.194\newline{\scriptsize {[}+0.141, +0.249{]}} & holds \\
31 & TabPFN \ensuremath{-} selection, larger pool, 58 separate datasets, interval above 0 & +0.166\newline{\scriptsize {[}+0.113, +0.224{]}} & holds \\
32 & TabPFN \ensuremath{-} ceiling, larger pool, 58 separate datasets, interval above 0 & +0.095\newline{\scriptsize {[}+0.047, +0.150{]}} & holds \\
33 & FlexTab anomaly model \ensuremath{-} selection, main tasks, interval above 0 & +0.144\newline{\scriptsize {[}+0.121, +0.168{]}} & holds \\
34 & FlexTab anomaly model \ensuremath{-} \(O_S\), main tasks, interval above 0 & +0.107\newline{\scriptsize {[}+0.086, +0.130{]}} & holds \\
35 & FlexTab anomaly model \ensuremath{-} TabPFN, main tasks, interval above 0 & \ensuremath{-}0.014\newline{\scriptsize {[}\ensuremath{-}0.022, \ensuremath{-}0.007{]}} & not met \\
36 & FlexTab anomaly model \ensuremath{-} D, new type, interval above 0 & +0.013\newline{\scriptsize {[}\ensuremath{-}0.026, +0.072{]}} & not met \\
37 & FlexTab anomaly model \ensuremath{-} selection, 58 separate datasets, interval above 0 & +0.202\newline{\scriptsize {[}+0.138, +0.271{]}} & holds \\
38 & LimiX \ensuremath{-} D, new type, interval above \ensuremath{-}0.02 & +0.022\newline{\scriptsize {[}\ensuremath{-}0.025, +0.088{]}} & not met \\
39 & LimiX \ensuremath{-} \(O_S\), mixed, interval above 0 & +0.173\newline{\scriptsize {[}+0.118, +0.238{]}} & holds \\
40 & LimiX \ensuremath{-} \(O_S\), known type, interval above 0 & +0.374\newline{\scriptsize {[}+0.277, +0.466{]}} & holds \\
41 & TabPFN with one label \ensuremath{-} choice with all labels, 25 detectors, 58 separate datasets, interval above 0 & +0.089\newline{\scriptsize {[}+0.049, +0.133{]}} & holds \\
42 & TabPFN with two labels \ensuremath{-} choice with all labels, 25 detectors, 58 separate datasets, interval above 0 & +0.133\newline{\scriptsize {[}+0.083, +0.186{]}} & holds \\
43 & TabPFN with one label \ensuremath{-} choice with all labels, larger pool, 58 separate datasets, interval above 0 & +0.031\newline{\scriptsize {[}\ensuremath{-}0.001, +0.063{]}} & not met \\
44 & TabPFN with two labels \ensuremath{-} choice with all labels, larger pool, 58 separate datasets, interval above 0 & +0.075\newline{\scriptsize {[}+0.036, +0.119{]}} & holds \\
45 & TabPFN \ensuremath{-} ZEN, 58 separate datasets, interval above 0 & +0.203\newline{\scriptsize {[}+0.139, +0.271{]}} & holds \\
46 & TabPFN \ensuremath{-} ZEN, main tasks, interval above 0 & +0.156\newline{\scriptsize {[}+0.135, +0.179{]}} & holds \\
47 & TabPFN \ensuremath{-} ZEN, known type, interval above 0 & +0.418\newline{\scriptsize {[}+0.307, +0.516{]}} & holds \\
48 & TabPFN \ensuremath{-} ZEN, new type, interval above 0 & +0.038\newline{\scriptsize {[}\ensuremath{-}0.002, +0.080{]}} & not met \\
49 & TabPFN \ensuremath{-} selection among the 25 detectors and ZEN, 58 separate datasets, interval above 0 & +0.190\newline{\scriptsize {[}+0.130, +0.254{]}} & holds \\
\bottomrule
\end{tabularx}
\end{table*}

\textbf{Order of events.} Rules 1 to 5 were written before any method was scored on a task that the cleaning changed; scores on the tasks before cleaning were known. The lead is clear on the changed tasks too (Appendix A). Rules 6 to 9 were written before any score of the larger pool on these tasks was analyzed, rules 21 to 24 before any method was scored on the 58 datasets, and rules 25 to 32 before the scores they concern were computed, when all other results were known, including the first scores on the 58 datasets. Rules 33 to 37 were written before FlexTab was scored on any task, and rules 38 to 40 before LimiX was scored on any of the 59 tasks they concern. Rules 41 to 49 came last, before ZEN was run on any task and before TabPFN was run with one to three labels on the 58 datasets; the results of Table 2 on the main tasks were known. Rules 10 to 18 were written for the tasks before cleaning, each before the scores it concerns; the table gives their outcomes on the cleaned tasks. Rules 19 and 20 were written before the combined score was computed on the cleaned tasks. A comparison without a rule is exploratory. Rules 10 and 11 and the seven rules below concern logistic regression, a hedge and label-free selection, which are secondary questions here.

\textbf{The seven secondary rules} concern the tasks before cleaning. Two hold: logistic regression hedged with the default detector closes at least half of the distance to the best detector, and its gains persist when the easy anomalies are kept. Five are not met: that the hedge protects a learner on unseen classes (two rules), that selection by held-out clusters of normal records beats the default detector, that TabPFN and logistic regression both win on the OddBench tasks (only TabPFN does), and that averaging a detector and the classifier beats the classifier on mixed types.

\subsection{The separate test on genuine anomalies}\label{b8-the-separate-test-on-genuine-anomalies}

\textbf{Selection of the datasets.} OddBench has 690 public datasets, and the main study drew 187 of them. Of the other 503, 138 were usable after cleaning. Two separate readings by a language model (Claude Opus 5.6) judged each one from the names of its columns, label values and source, under rules written beforehand: a genuine anomaly is something that a user would want to detect, such as a fault, fraud, an attack, an error or a disease, and not a priority level, a product or a survey answer. The two readings agreed on 129 of the 138 datasets. Both called 66 datasets genuine. Three of these were dropped because at least one reading judged that a column nearly states the label; datasets with only a possible leak were kept and marked. A further five were dropped because too few columns or anomalies were left once identifier columns were removed. The remaining 58 share no repository with a dataset of the main study or of the development, a comparison of records and columns found no copy, and they have 2 to 300 columns (median 7). Tables B17 and B18 show the label values, so that a reader can judge each case.

\begin{table*}[t]
\centering
\caption{\textbf{Table B16.} All methods on the separate test: 58 datasets with genuine anomalies, one from each of 58 code repositories, five random labels, 2\% anomaly rate, 10 repetitions (\(\mathrm{ap\_norm}\); 95\% intervals from resampling the repositories). FlexTab has 5 repetitions and is compared on these. An empty cell marks a comparison that does not apply or is not shown.}
\small\setlength{\tabcolsep}{4pt}%
\setlength{\tabcolsep}{4pt}
\begin{tabularx}{\textwidth}{>{\hsize=1.214\hsize\raggedright\arraybackslash}X >{\hsize=0.536\hsize\raggedleft\arraybackslash}X >{\hsize=1.125\hsize\raggedright\arraybackslash}X >{\hsize=1.125\hsize\raggedright\arraybackslash}X}
\toprule
Method & Mean & \ensuremath{-} selection & \ensuremath{-} \(O_S\) \\
\midrule
Default detector D & 0.079 & & \\
Label-based selection & 0.091 & & \\
ZEN, pretrained, no labels & 0.102 & +0.011\newline{\scriptsize {[}\ensuremath{-}0.019, +0.043{]}} & \ensuremath{-}0.038\newline{\scriptsize {[}\ensuremath{-}0.071, \ensuremath{-}0.007{]}} \\
Ceiling \(O_S\) & 0.140 & & \\
DevNet & 0.116 & +0.025\newline{\scriptsize {[}\ensuremath{-}0.017, +0.063{]}} & \ensuremath{-}0.025\newline{\scriptsize {[}\ensuremath{-}0.069, +0.015{]}} \\
PReNet & 0.139 & +0.048\newline{\scriptsize {[}+0.009, +0.088{]}} & \ensuremath{-}0.001\newline{\scriptsize {[}\ensuremath{-}0.041, +0.038{]}} \\
Deep SAD & 0.163 & +0.072\newline{\scriptsize {[}+0.036, +0.112{]}} & +0.023\newline{\scriptsize {[}\ensuremath{-}0.009, +0.059{]}} \\
FEAWAD & 0.058 & \ensuremath{-}0.033\newline{\scriptsize {[}\ensuremath{-}0.072, 0.000{]}} & \ensuremath{-}0.082\newline{\scriptsize {[}\ensuremath{-}0.127, \ensuremath{-}0.044{]}} \\
RoSAS & 0.151 & +0.060\newline{\scriptsize {[}+0.015, +0.107{]}} & +0.011\newline{\scriptsize {[}\ensuremath{-}0.035, +0.058{]}} \\
XGBOD & 0.173 & +0.082\newline{\scriptsize {[}+0.050, +0.119{]}} & +0.033\newline{\scriptsize {[}+0.004, +0.068{]}} \\
Logistic regression & 0.110 & +0.019\newline{\scriptsize {[}\ensuremath{-}0.029, +0.064{]}} & \ensuremath{-}0.031\newline{\scriptsize {[}\ensuremath{-}0.081, +0.017{]}} \\
Random forest & 0.161 & +0.070\newline{\scriptsize {[}+0.019, +0.124{]}} & +0.021\newline{\scriptsize {[}\ensuremath{-}0.030, +0.074{]}} \\
XGBoost & 0.151 & +0.060\newline{\scriptsize {[}+0.010, +0.111{]}} & +0.011\newline{\scriptsize {[}\ensuremath{-}0.041, +0.063{]}} \\
CatBoost & 0.173 & +0.082\newline{\scriptsize {[}+0.034, +0.132{]}} & +0.032\newline{\scriptsize {[}\ensuremath{-}0.016, +0.083{]}} \\
TabICL & 0.290 & +0.200\newline{\scriptsize {[}+0.139, +0.264{]}} & +0.150\newline{\scriptsize {[}+0.095, +0.212{]}} \\
TabPFN & 0.305 & +0.214\newline{\scriptsize {[}+0.150, +0.282{]}} & +0.164\newline{\scriptsize {[}+0.105, +0.229{]}} \\
LimiX & 0.313 & +0.222\newline{\scriptsize {[}+0.155, +0.291{]}} & +0.172\newline{\scriptsize {[}+0.110, +0.240{]}} \\
FlexTab, classifier & 0.285 & +0.193\newline{\scriptsize {[}+0.131, +0.261{]}} & +0.145\newline{\scriptsize {[}+0.084, +0.211{]}} \\
FlexTab, anomaly model & 0.293 & +0.202\newline{\scriptsize {[}+0.138, +0.271{]}} & +0.153\newline{\scriptsize {[}+0.092, +0.221{]}} \\
\bottomrule
\end{tabularx}
\end{table*}

On these datasets five labels do not find a clearly better detector: selection exceeds the default detector by +0.012 {[}\ensuremath{-}0.002, +0.030{]}. TabPFN is more than 0.02 above selection on 40 of the 58 datasets. It is more than 0.02 above the ceiling on 30 and more than 0.02 below it on 5; the median gain is 0.027. Ten datasets supply 55\% of its total gain over selection. The 23 datasets on which a random forest with all labels reaches a ROC-AUC of 0.9 or more supply 94\% of the lead over the ceiling. TabPFN exceeds CatBoost by +0.132 {[}+0.082, +0.189{]}, and LimiX is level with TabPFN (+0.008 {[}\ensuremath{-}0.004, +0.018{]}).

\textbf{Doubtful labels} (exploratory). In 11 of the 58 datasets the label records the result of a sports action (3), of an examination or a candidate check (4), or of a prediction or an experimental trial (4), which not every reader would call an anomaly. Without them TabPFN exceeds selection by +0.256 {[}+0.181, +0.337{]} and the ceiling by +0.202 {[}+0.131, +0.280{]}.

\textbf{Possible leaks.} Before scoring, 20 of the 58 datasets were marked because a column might give the label away. On the 38 others TabPFN exceeds selection by +0.246 {[}+0.164, +0.335{]}, the ceiling by +0.190 {[}+0.113, +0.274{]} and XGBOD by +0.138 {[}+0.086, +0.198{]}. The leak search of Appendix B.5 finds such columns in six of the 58; without these six, TabPFN exceeds selection by +0.203 {[}+0.139, +0.276{]} and the ceiling by +0.159 {[}+0.098, +0.229{]}.

\textbf{Checks.} On five datasets of the main study, a second run gives the same mean for every method within 0.002. Trained on five normal records labeled as anomalies, CatBoost reaches 0.012 and LimiX 0.028 on the 58 datasets, both below the default detector (0.079). LimiX exceeds 0.1 on four of them, up to 0.141. A high value in this control could mean that a method learns from the evaluation records. Scored alone, an anomaly keeps its score (largest change 0.001, on the main task with the highest value), so this is not the case. One of the 25 detectors, CBLOF, cannot be fitted on four datasets, where the pool has 24 candidates.

\textbf{CatBoost and LimiX on the main tasks.} No rule was set for this comparison. LimiX exceeds selection by +0.178 {[}+0.153, +0.205{]} and TabPFN by +0.020 {[}+0.015, +0.026{]}, and TabPFN exceeds CatBoost by +0.080 {[}+0.065, +0.097{]}. LimiX is above the ceiling by +0.141 {[}+0.118, +0.167{]} and matches or beats selection on 99\% of the tasks. Both methods have one setting and use the rows, labels and evaluation sets of the main study. LimiX is run for five repetitions, and each difference uses the repetitions that both methods have. LimiX is more than 0.02 above TabPFN on 93 tasks and more than 0.02 below it on 14; the median difference is 0.006. It exceeds XGBOD by +0.116 {[}+0.098, +0.136{]}. In one repetition of one task LimiX cannot be fitted, because one record holds a value of about \(3 \times 10^{26}\); that repetition is left out.

\textbf{FlexTab.} FlexTab uses the same normals, labels and evaluation sets as the other methods, with five repetitions, and no fit failed. On the main tasks its anomaly model is level with its classifier (\ensuremath{-}0.002 {[}\ensuremath{-}0.006, +0.001{]}) and with TabICL (\ensuremath{-}0.006 {[}\ensuremath{-}0.014, +0.002{]}), and below LimiX (\ensuremath{-}0.034 {[}\ensuremath{-}0.045, \ensuremath{-}0.025{]}). On the 58 separate datasets it is level with TabPFN (\ensuremath{-}0.013 {[}\ensuremath{-}0.032, +0.002{]}). With the normals unlabeled, as released, the anomaly model scores 0.207 on the main tasks, 0.285 on the separate datasets and 0.178 on the new type, where it is level with the default detector (+0.005 {[}\ensuremath{-}0.039, +0.066{]}). The gap to TabPFN lies mainly on tasks that TabPFN solves well: it is 0.001 on the 183 main tasks where TabPFN scores below 0.2 and 0.041 on the 38 where it scores above 0.6. On the known type part of the gap comes from the limit on the number of columns: it is 0.113 on the 15 tasks with more than 250 columns and at most 0.011 in each narrower group.

\begin{table*}[t]
\centering
\caption{\textbf{Table B17.} The separate test, datasets 1 to 29 in alphabetical order. The second column gives the label value of the anomalies and, in parentheses, of the normal records. The mark \ensuremath{^\circ} shows a possible leak, set before scoring.}
\small\setlength{\tabcolsep}{4pt}%
\small
\setlength{\tabcolsep}{4pt}
\begin{tabularx}{\textwidth}{>{\hsize=1.289\hsize\raggedright\arraybackslash}X >{\hsize=1.640\hsize\raggedright\arraybackslash}X >{\hsize=0.763\hsize\raggedleft\arraybackslash}X >{\hsize=0.660\hsize\raggedleft\arraybackslash}X >{\hsize=0.647\hsize\raggedleft\arraybackslash}X}
\toprule
Dataset & Anomaly (normal) & Selection & \(O_S\) & TabPFN \\
\midrule
Academic Anomaly & Attack (Normal) & 0.477 & 0.571 & 0.989 \\
Bankruptcy Status & failed (alive) & 0.018 & 0.039 & 0.025 \\
Blacklist Spam & anomaly-spam (background) & 0.019 & 0.024 & 0.847 \\
Blockchain Transaction\ensuremath{^\circ} & failure (success) & 0.022 & 0.081 & 0.060 \\
Business Fraud\ensuremath{^\circ} & IRREGULAR (REGULAR) & 0.006 & 0.021 & 0.007 \\
Candidate Vetting\ensuremath{^\circ} & failed (passed) & 0.016 & 0.032 & 0.013 \\
Carrefour Sales Defects & product defects (No Cancelation or Refund) & 0.009 & 0.027 & 0.016 \\
Chicago Food Inspection\ensuremath{^\circ} & Fail (Pass) & 0.013 & 0.024 & 0.010 \\
Code Commit Metrics & buggy (clean) & 0.059 & 0.083 & 0.066 \\
Confidence Metrics & Error (Correct) & 0.053 & 0.085 & 0.067 \\
Coral Disease & Growth anomalies (No Disease) & 0.098 & 0.185 & 0.481 \\
Corporate Bond Default\ensuremath{^\circ} & DEFAULTED (FIXED) & 0.037 & 0.066 & 0.251 \\
Covid Testing Data\ensuremath{^\circ} & invalid (positive; negative) & 0.088 & 0.104 & 0.257 \\
Credit Default & default (good) & 0.005 & 0.027 & 0.027 \\
Crop Production & invalid (valid) & 0.070 & 0.384 & 0.652 \\
Data Validation Entries & INVALID (VALID) & 0.013 & 0.026 & 0.045 \\
Delivery Root Cause & FAIL (PASS) & 0.013 & 0.037 & 0.020 \\
Distillation Process\ensuremath{^\circ} & Errors (OK) & 0.054 & 0.118 & 0.433 \\
Electronic Testing\ensuremath{^\circ} & FAIL (PASS) & 0.034 & 0.064 & 0.095 \\
Email Phishing Detection & phishing (benign) & 0.155 & 0.200 & 0.908 \\
Employee Location Anomalies & failed (success) & 0.004 & 0.019 & 0.006 \\
Fan Audio Monitoring & fan abnormal (fan normal) & 0.471 & 0.646 & 0.927 \\
Fraudulent Sales & fraud (ok) & 0.040 & 0.136 & 0.146 \\
Fraudulent Transactions & fraud (legit) & 0.143 & 0.204 & 0.613 \\
Gas Benchmark\ensuremath{^\circ} & anomaly (nominal) & 0.059 & 0.085 & 0.867 \\
Gaze Tracking\ensuremath{^\circ} & Invalid (Valid) & 0.307 & 0.404 & 0.992 \\
Healthcare Messages & Failed (Success) & 0.022 & 0.048 & 0.070 \\
Hockey Gameplay & failed (successful) & 0.004 & 0.032 & 0.007 \\
Industrial Fan Vibration & Blade Fault (On) & 0.805 & 0.877 & 0.975 \\
\bottomrule
\end{tabularx}
\end{table*}

\begin{table*}[t]
\centering
\caption{\textbf{Table B18.} The separate test, datasets 30 to 58.}
\small\setlength{\tabcolsep}{4pt}%
\small
\setlength{\tabcolsep}{4pt}
\begin{tabularx}{\textwidth}{>{\hsize=1.144\hsize\raggedright\arraybackslash}X >{\hsize=1.786\hsize\raggedright\arraybackslash}X >{\hsize=0.763\hsize\raggedleft\arraybackslash}X >{\hsize=0.660\hsize\raggedleft\arraybackslash}X >{\hsize=0.647\hsize\raggedleft\arraybackslash}X}
\toprule
Dataset & Anomaly (normal) & Selection & \(O_S\) & TabPFN \\
\midrule
Industrial Sensor\ensuremath{^\circ} & Failed (Complete) & 0.015 & 0.060 & 0.043 \\
Job Status Monitoring\ensuremath{^\circ} & Error (Executed) & 0.036 & 0.077 & 0.271 \\
Learning Analytics\ensuremath{^\circ} & Fail (Pass) & 0.064 & 0.118 & 0.246 \\
Legal Education & Failed or not attempted (Passed) & 0.031 & 0.077 & 0.130 \\
Loan Performance & Default (Repaid) & 0.196 & 0.304 & 0.726 \\
Loyalty Fraud & fraud (legit) & 0.055 & 0.093 & 0.216 \\
Mass Balance Check\ensuremath{^\circ} & fail (pass) & 0.019 & 0.049 & 0.041 \\
Mechanical Testing & fail (pass; near) & 0.568 & 0.691 & 0.853 \\
Medical Vocabulary & anomaly (nominal) & 0.414 & 0.542 & 0.712 \\
Mobile Perception & error (correct) & 0.032 & 0.062 & 0.043 \\
Network Malware & malware (benign) & 0.083 & 0.129 & 0.575 \\
Order Transmission & Transmission Failure (Sent via Email) & 0.008 & 0.012 & 0.032 \\
Player Match Events\ensuremath{^\circ} & fail (success) & 0.030 & 0.061 & 0.054 \\
Process State\ensuremath{^\circ} & failure (success) & 0.014 & 0.057 & 0.032 \\
Project Issue Tracking & Defect (Story; Task) & 0.035 & 0.086 & 0.199 \\
Psych Trial Accuracy & error (correct) & 0.013 & 0.042 & 0.022 \\
Restaurant Inspections & Fail (Pass) & 0.009 & 0.043 & 0.013 \\
Sales Fraud Detection & SUSPECTED FRAUD (COMPLETE) & 0.037 & 0.088 & 0.646 \\
Sales Task Status & Failed (Completed) & 0.060 & 0.148 & 0.573 \\
Snow Depth Monitoring & pressure transducer failure (measured) & 0.112 & 0.206 & 0.306 \\
Soccer Actions\ensuremath{^\circ} & fail (success) & 0.026 & 0.062 & 0.041 \\
Spam Detection & spam (normal) & 0.017 & 0.028 & 0.019 \\
Student Assessment\ensuremath{^\circ} & Fail (Pass) & 0.011 & 0.030 & 0.016 \\
TVShow Anomalies & ERROR IN ACT PARSING (ONE; THREE; FOUR; FIVE; TEASER) & 0.054 & 0.070 & 0.948 \\
Text Message Spam & spam (ham) & 0.118 & 0.172 & 0.746 \\
Text Parsing Status\ensuremath{^\circ} & FAIL (SUCCESS) & 0.033 & 0.050 & 0.166 \\
VGG16 CIFAR100 Metrics & Fail (Pass) & 0.041 & 0.056 & 0.052 \\
Viral Infection\ensuremath{^\circ} & fail (pass) & 0.025 & 0.054 & 0.046 \\
You Tube Face Detection & exception (True; False) & 0.008 & 0.025 & 0.029 \\
\bottomrule
\end{tabularx}
\end{table*}

\section{Further related work}\label{appendix-c-further-related-work}

\textbf{Semi-supervised detection.} Semi-supervised detectors learn anomaly scores from normal or unlabeled data and a few labeled anomalies \cite{ref9, ref10, ref11, ref12, ref13, ref14}, and ADGym \cite{ref16} selects designs of weakly supervised detectors with labels. Bouman et al. \cite{ref17} find simple neighbor methods hard to beat. ICLAD \cite{ref19} pretrains an in-context anomaly detector on synthetic tables; its paper names no public code or weights. FlexTab \cite{ref91} trains one encoder and a decoder for each task, anomaly detection among them, on a large corpus of real tables; Table 1 and Appendix B.8 give its results on our tasks. Labeled anomalies with a pool of unlabeled points form a positive-unlabeled problem \cite{ref21}.

\textbf{Selecting and weighting detectors.} Without labels, selectors use criteria computed from a detector's own output \cite{ref22, ref23}, meta-learning from a labeled corpus \cite{ref24, ref25, ref26, ref27}, consensus among detectors \cite{ref28, ref29} or synthetic anomalies generated from normal data \cite{ref30, ref31, ref32}. Deep detectors are strongly sensitive to their hyperparameters \cite{ref33}; related work selects detectors with dataset features \cite{ref34} and tunes graph detectors without labels \cite{ref35}. Selection by held-out clusters follows an earlier study of normal data \cite{ref36}. Zero-shot models \cite{ref37, ref38, ref39} replace selection with one detector pretrained on synthetic tasks. Two methods use a pretrained tabular model as a detector without labels: ZEN \cite{ref95} measures distances in the features of a frozen TabPFN (results in Sections 4.2 and 4.4), and TaskBridge \cite{ref100} builds virtual prediction tasks from the normal data. With labels, Soenen et al. \cite{ref4} tune detectors on small validation sets, and OneShot \cite{ref5} finds that weighting time-series detectors by labels beats selection but stays below the best detector of each series. AutoOD \cite{ref6} combines 156 configurations without labels. Labels have also been used to weight contextual detectors \cite{ref40} and to reweight ensembles through active learning \cite{ref41, ref42, ref43}, or split between active learning and learning to reject \cite{ref44, ref45}. Local-competence ensembles select or weight detectors per region of the data \cite{ref46, ref47}. Oliver et al. \cite{ref48} showed for semi-supervised image classification that small validation sets make model selection unreliable.

\textbf{Benchmarks and their critics.} ADBench \cite{ref1} finds no method statistically best over 57 datasets, and Campos et al. \cite{ref2} show that normalization, duplicate removal and outlier ratio each change method rankings. Emmott et al. \cite{ref50} convert classification data into anomaly tasks, MacrOData \cite{ref51} provides thousands of tabular tasks, and TSB-AD \cite{ref52} curates time series. Later studies cover model selection \cite{ref53}, clustering-based detectors \cite{ref54}, calibration \cite{ref55} and evaluation beyond accuracy \cite{ref56}. Popular benchmarks contain trivial and mislabeled anomalies \cite{ref57}, leakage \cite{ref58} and anomalies that a per-feature rule catches \cite{ref59}. The metric alone can change which detector wins \cite{ref60}, and average precision is not comparable across anomaly rates \cite{ref61, ref62}; precision-recall gain \cite{ref63} corrects for the base rate on a harmonic scale, our metric on a linear one.

\textbf{The closest prior work.} Table C1 lists what each study compares.

\begin{table*}[t]
\centering
\caption{\textbf{Table C1.} What the closest prior work compares (yes: part of that paper's comparison as described in it; blank: not part of it).}
\small\setlength{\tabcolsep}{4pt}%
\scriptsize
\setlength{\tabcolsep}{3pt}
\begin{tabularx}{\textwidth}{>{\hsize=1.228\hsize\raggedright\arraybackslash}X >{\hsize=0.990\hsize\raggedright\arraybackslash}X >{\hsize=0.832\hsize\centering\arraybackslash}X >{\hsize=0.832\hsize\centering\arraybackslash}X >{\hsize=1.228\hsize\centering\arraybackslash}X >{\hsize=0.891\hsize\centering\arraybackslash}X >{\hsize=0.990\hsize\centering\arraybackslash}X >{\hsize=0.990\hsize\centering\arraybackslash}X >{\hsize=1.018\hsize\centering\arraybackslash}X}
\toprule
Work & Data & Labels used to select & Labels used to weight & Labels used to train & Same labels for every use & Ceiling of selection measured & Impure normal data tested & Held-out tasks fixed in advance \\
\midrule
ADBench \cite{ref1} & tabular, CV, NLP & & & yes (vs best unsupervised) & & & & \\
Soenen et al. \cite{ref4} & tabular & yes (tuning) & & & & yes (per algorithm) & & \\
WSADBench \cite{ref3} & four modalities & & & yes & & & yes (unlabeled data) & \\
AutoOD \cite{ref6} & tabular & & & yes (baseline, half of each dataset) & & yes & & \\
OneShot \cite{ref5} & time series & yes & yes & & & yes & & \\
Calikus et al. \cite{ref40} & tabular, contextual & & yes (active) & & & & & \\
Perini et al. \cite{ref44}, Stradiotti et al. \cite{ref45} & tabular & & & yes (active vs reject) & & & & \\
This paper & tabular & yes & yes & yes & yes & yes & yes & yes \\
\bottomrule
\end{tabularx}
\end{table*}

\begin{table*}[t]
\centering
\caption{\textbf{Table C2.} WSADBench \cite{ref3} and this study side by side.}
\small\setlength{\tabcolsep}{4pt}%
\setlength{\tabcolsep}{4pt}
\begin{tabularx}{\textwidth}{>{\hsize=0.663\hsize\raggedright\arraybackslash}X >{\hsize=1.075\hsize\raggedright\arraybackslash}X >{\hsize=1.262\hsize\raggedright\arraybackslash}X}
\toprule
& WSADBench \cite{ref3} & This study \\
\midrule
Question & Which algorithm detects best with few, coarse or wrong labels? & What should a few labels be used for? \\
Labels used to choose a detector & no & yes, among 25 detectors and in a larger pool of up to 85 \\
Unsupervised reference in the main tables & the detector of median performance & default detector, selection, and the best detector in hindsight \\
Training background & unlabeled records, treated as normal & known normal records; 5\% contamination tested separately \\
Tabular test data & 47 datasets of ADBench & 294 tasks from OvrBench and OddBench; 58 further OddBench datasets with genuine anomalies \\
Repeated records and easy anomalies & removal not described & removed by fixed rules; easy anomalies also tested when kept \\
Value of labels for choosing against training & not studied & one label for training against all labels for choosing (Table 2) \\
Score & AUC-PR and ROC-AUC at each dataset's own anomaly rate & average precision, normalized at a fixed 2\% rate \\
Number of labels & 1 to 50, and 1\% to 100\% of the anomalies & mainly 5; other budgets in Table B3 \\
New anomaly types & mixes of known and new types, with a share of new types that rises toward 100\% (its Section 4.2.4) & 59 mostly tabular tasks with five labels; known, new and mixed types scored apart, against the default detector and the ceiling \\
Covered by one study only & coarse labels, label noise in depth, images, text and video & detector selection and its ceiling, label sources such as alerts \\
\bottomrule
\end{tabularx}
\end{table*}

\end{document}

%% file: html2tex_compat.tex
\usepackage{caption}
\usepackage{tabularx}
\usepackage{multirow}   % pandoc emits \multirow for HTML rowspan (two-row) table headers
\usepackage{array}
\usepackage{longtable}
\usepackage{booktabs}

\usepackage{float}
\usepackage{placeins}

\usepackage{graphicx}
\usepackage{xcolor}

\usepackage{fvextra}

\usepackage{amsmath}
\usepackage{amssymb}
\makeatletter
\@ifundefined{XeTeXrevision}{\@ifundefined{directlua}{%
\usepackage{newunicodechar}%
\let\hhtx@nuc\newunicodechar
\def\newunicodechar#1#2{\ifcsname u8:\detokenize{#1}\endcsname\else\hhtx@nuc{#1}{#2}\fi}%
\newunicodechar{∈}{\ensuremath{\in}}\newunicodechar{∉}{\ensuremath{\notin}}%
\newunicodechar{≤}{\ensuremath{\leq}}\newunicodechar{≥}{\ensuremath{\geq}}%
\newunicodechar{≠}{\ensuremath{\neq}}\newunicodechar{≈}{\ensuremath{\approx}}%
\newunicodechar{×}{\ensuremath{\times}}\newunicodechar{±}{\ensuremath{\pm}}%
\newunicodechar{−}{\ensuremath{-}}\newunicodechar{∼}{\ensuremath{\sim}}%
\newunicodechar{∝}{\ensuremath{\propto}}\newunicodechar{∞}{\ensuremath{\infty}}%
\newunicodechar{∑}{\ensuremath{\sum}}\newunicodechar{√}{\ensuremath{\surd}}%
\newunicodechar{→}{\ensuremath{\rightarrow}}\newunicodechar{·}{\ensuremath{\cdot}}%
\newunicodechar{α}{\ensuremath{\alpha}}\newunicodechar{β}{\ensuremath{\beta}}%
\newunicodechar{γ}{\ensuremath{\gamma}}\newunicodechar{δ}{\ensuremath{\delta}}%
\newunicodechar{ε}{\ensuremath{\epsilon}}\newunicodechar{θ}{\ensuremath{\theta}}%
\newunicodechar{κ}{\ensuremath{\kappa}}\newunicodechar{λ}{\ensuremath{\lambda}}%
\newunicodechar{μ}{\ensuremath{\mu}}\newunicodechar{π}{\ensuremath{\pi}}%
\newunicodechar{ρ}{\ensuremath{\rho}}\newunicodechar{σ}{\ensuremath{\sigma}}%
\newunicodechar{τ}{\ensuremath{\tau}}\newunicodechar{φ}{\ensuremath{\phi}}%
\newunicodechar{ω}{\ensuremath{\omega}}\newunicodechar{Δ}{\ensuremath{\Delta}}%
\newunicodechar{Σ}{\ensuremath{\Sigma}}\newunicodechar{Φ}{\ensuremath{\Phi}}%
\newunicodechar{Ω}{\ensuremath{\Omega}}\newunicodechar{…}{\ldots}%
\newunicodechar{▼}{\ensuremath{\blacktriangledown}}\newunicodechar{▲}{\ensuremath{\blacktriangle}}%
\newunicodechar{⊗}{\ensuremath{\otimes}}\newunicodechar{²}{\ensuremath{^{2}}}%
\let\newunicodechar\hhtx@nuc
}{}}{}
\makeatother

\usepackage{microtype}
\makeatletter
\@ifpackageloaded{hyperref}{%
  \hypersetup{%
    colorlinks=true,%
    linkcolor={black!75!blue},%
    citecolor={black!70!green},%
    urlcolor={black!60!blue},%
    breaklinks=true%
  }%
}{}
\makeatother

\providecommand{\tightlist}{\setlength{\itemsep}{0pt}\setlength{\parskip}{0pt}}

\providecommand{\htmlcenterskip}{4pt}

\providecommand{\Description}[2][]{}
\providecommand{\htxdensetablefont}{\footnotesize}

\usepackage{xurl}